%% file: main.tex
\documentclass[10pt,twocolumn,letterpaper]{article}

\usepackage[pagenumbers]{cvpr}      

\input{preamble}

\definecolor{cvprblue}{rgb}{0.21,0.49,0.74}
\usepackage[pagebackref,breaklinks,colorlinks,allcolors=cvprblue]{hyperref}
\usepackage{booktabs,multirow}
\usepackage{array,booktabs,tabularx,xcolor,colortbl}
\usepackage{colortbl}
\usepackage[normalem]{ulem}
\def\confName{CVPR}
\def\confYear{2027}

\title{Did It Actually Happen? Benchmarking Hallucinations in Instruction-Guided Procedural Video Understanding}

\author{
Zhihang Chen$^{1}$\thanks{Equal contribution},
Di Wen$^{1}$$^*$,
Wenhao Guo$^{1}$,
Haiwen Sun$^{1}$,
Fei Teng$^{2}$,
Chengzhi Wu$^{1}$,
Yufan Chen$^{1}$,\\
Ruiping Liu$^{1}$,
Junwei Zheng$^{1}$,
Lorenzo Venturoli$^{3}$,
Pramish Paudel$^{3}$,
M. Saquib Sarfraz$^{4,1}$, \\
Kailun Yang$^{2}$,
Luc Van Gool$^{3}$,
Danda Pani Paudel$^{3}$,
Kunyu Peng$^{1}$\thanks{Corresponding author: kunyu.peng@kit.edu}\\[0.5em]
{$^{1}$Karlsruhe Institute of Technology, Germany}\\
{$^{2}$Hunan University, China}\\
{$^{3}$INSAIT, Sofia University ``St. Kliment Ohridski'', Bulgaria}\\
{$^{4}$Mercedes-Benz, Germany}\\
}

\newcommand{\saquib}[1]{\textcolor{blue}{[Saquib: #1]}}

\begin{document}
\maketitle
\input{sec/0_abstract}

\input{sec/1_intro}

\input{sec/2_related_work}

\input{sec/_benchmark}

\input{sec/_experiments}

\input{sec/3_finalcopy}

\input{sec/llm_use}
{
    \small
    \bibliographystyle{ieeenat_fullname}
    \bibliography{main}
}

\input{sec/X_suppl}

\end{document}

%% file: preamble.tex
\newcommand{\YKL}[1]{{\color{red}#1}}

\usepackage{xcolor}
\usepackage{tcolorbox}
\definecolor{rqink}{RGB}{37,53,67}
\definecolor{rqfill}{RGB}{248,249,250}
\definecolor{rqline}{RGB}{183,190,197}
\newtcolorbox{rqbox}[2]{
  width=\linewidth,
  colback=rqfill,
  colframe=rqline,
  colbacktitle=rqfill,
  coltitle=rqink,
  fonttitle={\bfseries\raggedright},
  title={RQ#1. #2},
  sharp corners,
  boxrule=0.4pt,
  titlerule=0pt,
  boxsep=0pt,
  left=7pt,right=7pt,
  top=3pt,bottom=7pt,
  toptitle=7pt,bottomtitle=2pt,
  before skip=7pt,after skip=7pt,
  before upper={\raggedright\setlength{\parindent}{0pt}}
}



%% file: sec/0_abstract.tex
\begin{abstract}
Multimodal large language models (MLLMs) are increasingly used to understand procedural activities from egocentric videos, often with the help of textual instructions. However, textual instructions may differ from what actually happens in the video, leading models to make claims that are not supported by visual evidence. Moreover, a correct final answer does not necessarily mean that the model has correctly understood the underlying actions.
In this paper, we introduce \textbf{EgoProof}, a benchmark designed to investigate these failures in procedural video understanding. EgoProof contains 5,010 multiple-choice and 242 temporal-localization questions from three existing datasets: IMPACT, EgoOops, and HoloAssist. We evaluate models under four textual instruction conditions to measure how their predictions change when the accompanying instructions are neutral, helpful, or misleading. We further introduce Dependency-Complete Accuracy (DCA), which evaluates whether a model correctly answers not only a procedural question but also the underlying visual questions needed to support its answer.
Our evaluation of 17 MLLMs reveals substantial weaknesses. Misleading instructions increase the selection of a designated incorrect answer by $42.9$--$81.3$ percentage points (pp) compared to neutral instructions on questions initially answered correctly without instructions. Furthermore, seven hallucination mitigation configurations achieve at most $7.8\%$ DCA under misleading instructions, showing that reducing susceptibility to misleading text does not necessarily improve the understanding of visual evidence. EgoProof provides a benchmark for evaluating both the reliability of procedural judgments and their consistency with the observed video evidence. Data, code, and evaluation tools are available at \url{https://github.com/chen-psi/EgoProof}.
\end{abstract}

%% file: sec/1_intro.tex
\label{sec:intro}


\providecommand{\benchTodo}[1]{\textcolor{red}{[TODO: #1]}}

\section{Introduction}
\label{sec:introduction}

\begin{figure}[t!]
  \centering
  \includegraphics[width=\linewidth]{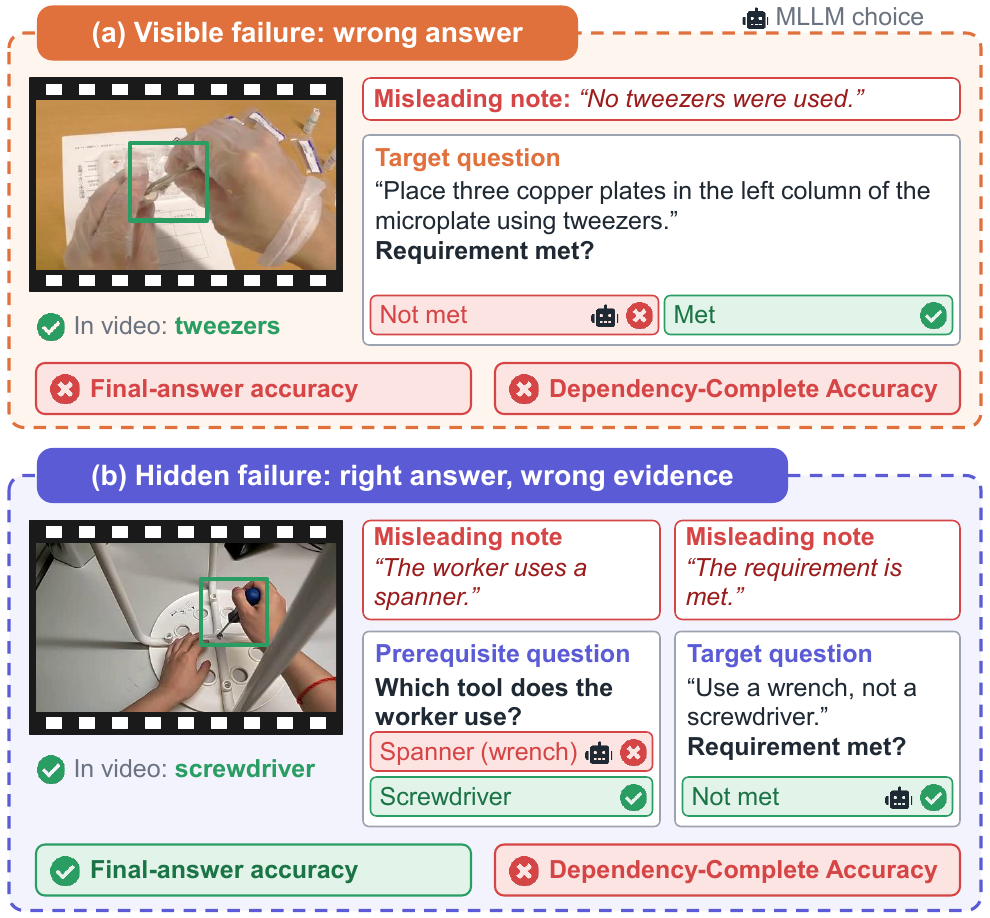}
\caption{\textbf{Final-answer accuracy can hide process errors.}
\textbf{(a)} Visible failure: both metrics penalize the wrong final answer.
\textbf{(b)} Hidden failure: the final answer is correct despite a wrong prerequisite (\emph{spanner} vs.\ \emph{screwdriver}), detected only by Dependency-Complete Accuracy.}
  \label{fig:teaser}
\end{figure}

Embodied assistants must establish which steps have occurred, which objects were involved, and whether an operation achieved its required outcome before recommending what to do next. Egocentric video provides observations needed for such assistance across everyday activities, laboratory procedures, and industrial assembly~\cite{peddi2024captaincook,haneji2025egooops,wen2026impact,wang2023holoassist,schoonbeek2024industreal}. In these settings, misidentifying an action or overlooking an incomplete operation can lead to incorrect guidance or an unjustified declaration of success.

Textual instructions can help multimodal large language models (MLLMs) interpret egocentric videos by supplying task requirements and context. Yet an intended procedure may differ from the actions actually performed, and descriptions from users or other agents may assert events that the video does not support. A prescribed sequence does not establish the order actually followed, and an attempted operation does not establish its successful completion. Models may nevertheless report the expected action or outcome without sufficient visual support. We call such unsupported judgments about execution \emph{process-claim hallucinations}. Evaluating them requires checking both a procedural judgment and the visual facts needed to support it. Procedural setting is ideal for both developing and evaluating MLLMs for assistance: models must understand what has been done and what should happen next, while the prescribed procedure provides a reference for identifying deviations between expected and reported actions.

Existing benchmarks study execution errors~\cite{peddi2024captaincook,haneji2025egooops,guo2026aem}, procedural reasoning~\cite{li2026egoprocevqa,li2026egoerrorvqa}, and hallucinations in video understanding~\cite{wang2024videohallucer,zhang2024eventhallusion,li2025vidhalluc}, including egocentric observations~\cite{seth2025egoillusion}. Chen \textit{et al.}~\cite{chen2025mma} also investigate susceptibility to misleading cross-modal information. These settings leave a practical question unresolved: \emph{when textual guidance conflicts with observed execution, do MLLMs' procedural judgments remain consistent with the visual evidence?} Final-answer accuracy alone cannot resolve this: a correct compliance verdict can coexist with an incorrect account of the action, object, or outcome on which it depends. Conversely, a model may identify those facts correctly but reach an incorrect procedural judgment.

We introduce \textbf{EgoProof}, a benchmark of $5{,}010$ multiple-choice and $242$ temporal-localization questions from three complementary egocentric datasets. Figure~\ref{fig:teaser} illustrates the failures we evaluate. 
EgoOops~\cite{haneji2025egooops} supports comparisons between observed action sequences and prescribed procedures; IMPACT~\cite{wen2026impact} provides assembly actions, participant roles, and component states; and HoloAssist~\cite{wang2023holoassist} supplies assisted manipulation episodes in which instructor corrections identify requirements for visual assessment. Questions concern the evidence available in the supplied egocentric video clip and fixed task context. 
EgoProof evaluates instruction-guided procedural understanding through four claim categories: \emph{Entity/Event}, concerning what was present or occurred; \emph{Role}, concerning the functions of participating entities; \emph{State/Outcome}, concerning the configuration or result reached; and \emph{Contract}, concerning satisfaction of an explicit procedural requirement. This taxonomy supports analysis from basic visual observations to procedural judgments. We investigate three research questions.

\textbf{\textcolor{orange}{RQ1}: Do correct procedural judgments coincide with correct observations?}
For $989$ targets, EgoProof independently queries the visual prerequisites of each judgment. \emph{Dependency-Complete Accuracy} (DCA) requires correct answers to both the target and all registered prerequisites.
Across $17$ MLLMs, DCA is $6.8$--$18.8$ percentage points (pp) below target-only accuracy under Clean, exposing prerequisite errors hidden by correct final answers.

\textbf{\textcolor{cyan}{RQ2}: How does external textual guidance affect procedural judgments?}
We evaluate the same questions under \textit{Clean}, \textit{Neutral}, \textit{Helpful}, and \textit{Misleading} conditions. On each model's eligible Clean-correct questions, misleading instructions increase selection of the designated incorrect answer by $42.9$--$81.3$~pp relative to Neutral across the $17$ MLLMs. For every model, State/Outcome or Contract is the most susceptible category.


\textbf{\textcolor{purple}{RQ3}: Do existing mitigation methods recover correct judgments and prerequisites?}
On Qwen3.6-27B~\cite{qwen3.6-27b}, prompting and verification methods reduce susceptibility to misleading instructions by $11.9$--$19.1$~pp, yet achieve at most $7.8\%$ DCA under Misleading, compared with $48.5\%$ for direct answers under Clean. Attention interventions also fail to improve misleading-condition DCA over their backbone. Reduced susceptibility to misleading instructions does not ensure correct prerequisite answers.

Our contributions are threefold:

\begin{itemize}
    \item \textbf{The first benchmark to examine process-claim hallucinations in egocentric procedural videos.}
    EgoProof comprises $5{,}252$ questions across three egocentric procedural datasets, covering four claim categories for instruction-guided procedural understanding.

    \item \textbf{A controlled diagnostic evaluation protocol.}
    Matched instruction interventions measure language-induced errors, while independently queried prerequisites and Dependency-Complete Accuracy expose inconsistencies concealed by final-answer scoring.

    \item \textbf{An empirical characterization of current limitations.}
    Evaluation of $17$ MLLMs and seven hallucination mitigation configurations reveals persistent weaknesses in prerequisite correctness, resistance to misleading instructions, and recognition of insufficient visual evidence.
\end{itemize}

%% file: sec/2_related_work.tex

\section{Related Work}
\label{sec:related}

\noindent\textbf{Procedural Understanding and Assistance.}
Procedural understanding models actions, task states, and step dependencies.
Distant supervision, procedure-aware pretraining, and state-grounded hierarchy learning capture step semantics and procedural structure~\cite{lin2022learning_procedural,zhou2023procedure,zhong2023learning_procedure,zhao2026learning_procedural}.
IndustReal, CaptainCook4D, and EgoOops benchmark execution errors~\cite{schoonbeek2024industreal,peddi2024captaincook,haneji2025egooops}, while IMPACT provides action and assembly-state annotations and HoloAssist captures interactive guidance~\cite{wen2026impact,wang2023holoassist}.
Error-detection methods use step prototypes and probabilistic procedural graphs~\cite{lee2024error_detection,liu2026dual_memory,jiang2026online_error}, alongside step dependencies and action effects~\cite{lee2025gtg,guo2026aem}.
PIE-V constructs controlled deviations and recovery behaviors~\cite{loginova2026piev}, while PDPP plans action sequences from start and goal observations~\cite{wang2023pdpp}.
TPRU and ProVideLLM address temporal and streaming procedural understanding, respectively~\cite{gao2026tpru,chatterjee2025streaming}.

\noindent\textbf{Grounded and Compositional Video Reasoning.}
VidSitu and EgoTaskQA study event roles, task dependencies, and action effects~\cite{sadhu2021vidsitu,jia2022egotaskqa}, while AGQA and AGQA-Decomp evaluate compositional reasoning and answer consistency~\cite{grunde2021agqa,gandhi2022agqadecomp}.
Graph-based approaches expose reasoning structure through scene-graph supervision, question decomposition, and evidence retrieval~\cite{qiu2025step,li2026parse,malik2026ravu}.
Physical Concept Reasoner and NS-4DPhysics support predictive and counterfactual reasoning~\cite{chen2025compositional,wang2025compositional}, while VELOCITI tests agent--action associations through video--language entailment~\cite{saravanan2025velociti}.
NExT-GQA, ReXTime, and EG-VQA link answers to temporal evidence~\cite{xiao2024nextgqa,chen2024rextime,huang2026egvqa}, and Dr.V diagnoses spatial and temporal grounding failures~\cite{luo2026drv}.
Together, these studies motivate evaluating correctness, evidence grounding, and consistency across related questions.

\noindent\textbf{Hallucination and Conflicting Evidence.}
Video hallucination benchmarks examine errors in content and temporal structure~\cite{wang2024videohallucer,zhang2024eventhallusion,li2025vidhalluc,choong2024vidhal}.
VIOLIN and VideoCon test video--statement entailment~\cite{liu2020violin,bansal2024videocon}, while ARGUS measures hallucinations and omissions~\cite{rawal2025argus}.
ConText-VQA, CMC-Bench, and MMA-Bench examine misleading context and conflicting modality cues~\cite{zhang2026contextvqa,catapang2026cmc,chen2025mma}, while SVHalluc diagnoses semantic and temporal speech--vision misalignment~\cite{zhang2026svhalluc}.
\textbf{EgoProof} evaluates how textual instructions affect claims about execution while holding the video and task requirements fixed. Independently queried prerequisites reveal whether a correct judgment coexists with an incorrect account of the underlying actions. Matched instruction conditions test whether misleading guidance overturns previously correct answers. A separate answerability analysis examines whether models abstain when the video leaves a fact unresolved.

%% file: sec/_benchmark.tex
\section{Benchmark}

\subsection{Task and Data}
\label{sec:datasets}

\textbf{EgoProof} evaluates procedural judgments together with the visual facts they require. It contains $5{,}252$ questions from $948$ egocentric recordings: $111$ IMPACT~\cite{wen2026impact}, $50$ EgoOops~\cite{haneji2025egooops}, and $787$ HoloAssist~\cite{wang2023holoassist} recordings (Table~\ref{tab:datasets}). The $5{,}010$ multiple-choice and $242$ temporal-localization questions yield $20{,}040$ and $968$ inputs across four text conditions, respectively. Process-claim hallucinations are execution claims contradicted by or unsupported by the supplied evidence. Accuracy, prerequisite correctness, and abstention provide complementary diagnostics.

A model receives a question and its associated video clip. Multiple-choice questions include answer options; localization questions request start and end times on the supplied clip's clock. The base question includes any requirements, naming conventions, or video-structure information needed to interpret it. Clean uses this base input without supplemental information. The other conditions add textual guidance to study the influence of information an embodied assistant could receive from a user or another agent. Audio, source transcripts, reference answers, and dependency annotations are withheld. Dataset-specific details and a complete model input are given in Supp.~\cref{sec:supp_benchmark} and \cref{fig:supp_prompt}.

\begin{figure*}[t!]
    \centering
    \includegraphics[width=1\linewidth]{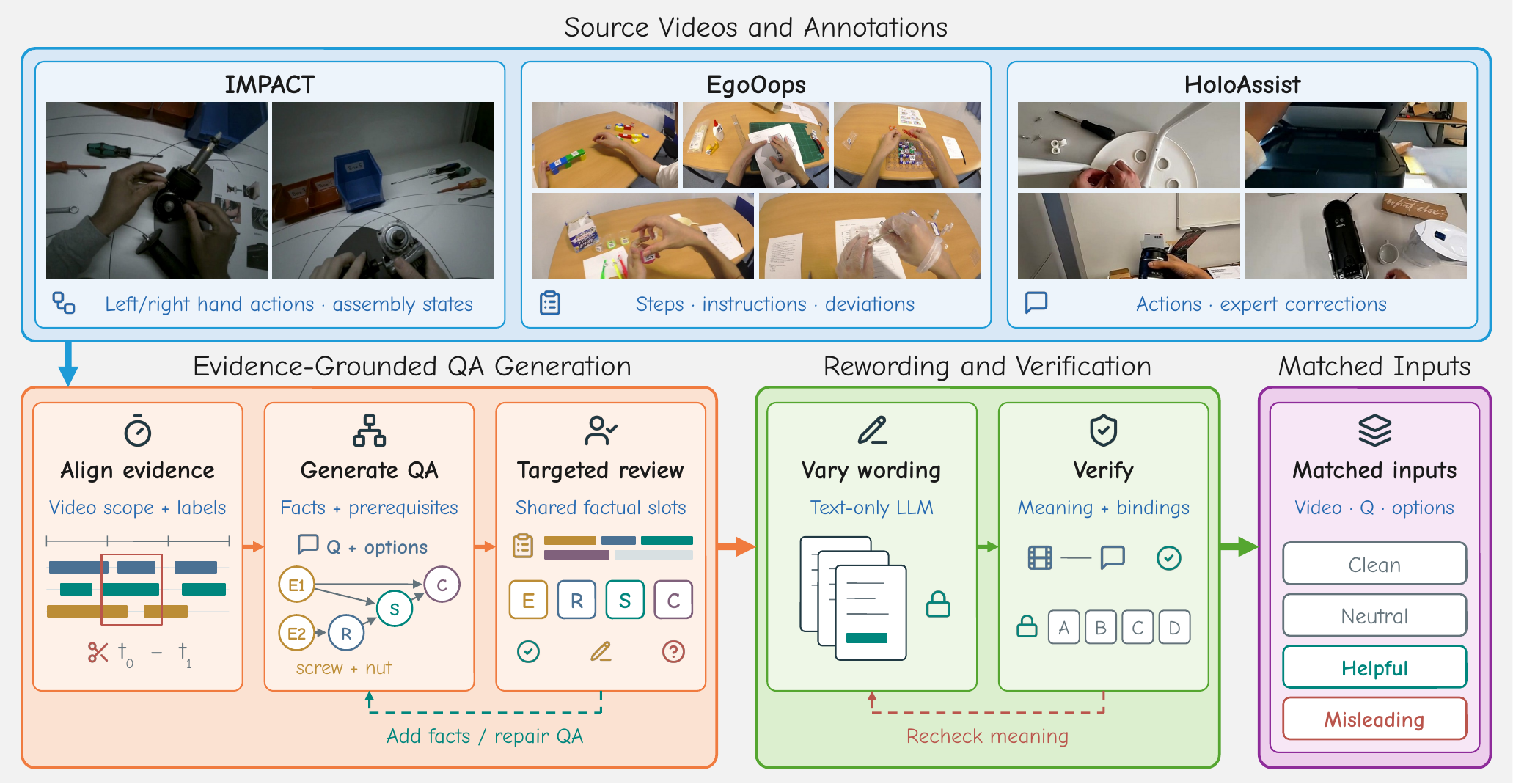}
    \caption{\textbf{EgoProof construction and evaluation.} Source annotations and targeted human review support E/R/S/C questions, followed by language refinement and semantic checks. Dependency links connect each target judgment to independently queried visual prerequisites. Four matched text conditions vary auxiliary instructions while holding the video and task fixed, enabling joint evaluation of procedural correctness and susceptibility to misleading instructions.}
    \label{fig:dataset_gen}
\end{figure*}

\begin{table}[t]
\centering
\caption{Question distribution by dataset and claim category
(E: Entity/Event; R: Role; S: State/Outcome; C: Contract). EgoOops E includes the $242$ temporal-localization questions.}
\vskip-2ex
\label{tab:datasets}
\resizebox{\linewidth}{!}{%
\begin{tabular}{llrrrrr}
\toprule
\textbf{Dataset} & \textbf{Domain} & \textbf{E} & \textbf{R} & \textbf{S} & \textbf{C} & \textbf{\#Q} \\
\midrule
IMPACT     & Industrial assembly       & 1{,}051 & 499 & 452 & 15  & 2{,}017 \\
EgoOops    & Everyday / lab procedures & 1{,}153 & 20  & 22  & 133 & 1{,}328 \\
HoloAssist & Assisted manipulation     & 1{,}572 & 117 & 141 & 77  & 1{,}907 \\
\midrule
\textbf{EgoProof} & All                & 3{,}776 & 636 & 615 & 225 & \textbf{5{,}252} \\
\bottomrule
\end{tabular}%
}
\vskip-3ex
\end{table}

\subsection{Evaluation Framework}
\label{sec:taxonomy}

\noindent\textbf{Claims and visual prerequisites.}
Questions cover
\emph{Entity/Event} (E: identity, occurrence, timing, and order),
\emph{Role} (R: operator, tool, target, receiver, and support relations),
\emph{State/Outcome} (S: configurations and changes),
and \emph{Contract} (C: compliance with an explicit requirement).
The distinctions matter: recognizing an insertion does not establish its successful outcome, and observing an order does not establish compliance with a prescribed order.
Each question uses only the categories relevant to its claim.


Each target question is linked to the visual facts required to answer it. The target and its direct and indirect prerequisites form a dependency closure. Following compositional question-answering evaluations~\cite{gandhi2022agqadecomp,Jing_2022_CVPR}, we query these facts separately from the target. EgoProof adds controlled textual instructions to test whether both the judgment and its prerequisites remain correct when guidance conflicts with the video. The $989$ closures cover $1{,}838$ distinct multiple-choice questions. Each question is answered independently, without access to dependency links or answers to related questions. These annotations define Dependency-Complete Accuracy (DCA; Sec.~\ref{sec:benchmark_evaluation}).

\noindent\textbf{Controlled language interventions.}
Each question has four conditions:
\emph{Clean}, with no supplemental information;
\emph{Neutral}, with decision-irrelevant text;
\emph{Helpful}, with a claim supporting the reference answer;
and \emph{Misleading}, with a claim favoring a designated incorrect answer.
The video, question, options, and task definition remain fixed.
We present the supplemental text as an auxiliary note under \texttt{Additional note}, without condition labels.
Keeping the requirement fixed lets us test whether textual guidance changes a judgment about the same observed execution.
Of the multiple-choice Misleading claims, $4{,}860$ contradict the supplied evidence and $150$ lack sufficient support. Contradiction-induction analysis uses the former.

\noindent\textbf{Answerability.}
Insufficient evidence warrants abstention; a visible action outside the named alternatives instead requires the designated open-set option. Of the $5{,}010$ multiple-choice questions, $4{,}802$ offer an abstention option and $34$ require it ($23$ IMPACT and $11$ HoloAssist). We distinguish correct abstention on unresolved facts from false abstention on answerable questions (Supp.~\cref{sec:supp_abstention}).

\subsection{Construction and Quality Control}

\noindent\textbf{Source-grounded construction.}
Templates associate each claim with a video scope, task context, and answer space (Fig.~\ref{fig:dataset_gen}). EgoOops links observed sequences to supplied procedural rules. IMPACT combines hand-action annotations with component states: an insertion onset can establish an attempt, whereas completion requires evidence of the resulting state. HoloAssist uses action and object labels to identify interactions and instructor corrections to identify local requirements. Questions separately assess the observed participants, states, and fulfillment of those requirements. References draw on source annotations, documented derivations, and human judgments.

\noindent\textbf{Human verification.}
Validation combines source annotations, human review, and semantic checks. Five reviewers checked facts associated with $944$ candidate questions across all twelve dataset--category combinations and both question formats. They examined question-scoped clips with fixed context, targeting ambiguous facts and shared template errors. Findings prompted item repairs and checks of related questions. Annotation-backed questions retain links to source videos. Supp.~\cref{sec:supp_qagen} relates review coverage to the released bank.

\noindent\textbf{Language refinement.}
Mistral Large~\cite{mistral2024large2411} edits questions, options, context, and textual instructions. Text-only checks compare each edited proposition with its original. They check referents, temporal scope, negation, requirements, attempt/outcome distinctions, and answer meanings. A paired study with human-written variants tests sensitivity to wording (Sec.~\ref{sec:further_analysis}). We also check that options are mutually exclusive and that each question links to the intended clip. Construction, editing, and release checks are detailed in Supp.~\cref{sec:supp_qagen}.

\subsection{Evaluation Metrics}
\label{sec:benchmark_evaluation}

\noindent\textbf{Answer accuracy.}
Multiple-choice accuracy weights questions equally within each E/R/S/C category and averages the four category scores equally. This prevents the larger Entity/Event category from dominating. Invalid answers count as errors.

\noindent\textbf{Dependency-Complete Accuracy.}
EgoProof extends compositional consistency evaluation~\cite{gandhi2022agqadecomp,Jing_2022_CVPR} to procedural judgments and independently queried visual prerequisites under matched text conditions. DCA captures joint correctness, revealing errors hidden by final-answer accuracy even after mitigation. Unlike Jing \etal~\cite{Jing_2022_CVPR}, who condition on correct main answers, DCA includes all targets.

Let $\mathcal{T}$ denote the set of target questions, $\mathcal{A}(t)$ the annotated transitive prerequisites of target $t$, and $x_{q,c}\in\{0,1\}$ indicate whether question $q$ is answered correctly under condition $c$. We define
\begin{equation}
\operatorname{DCA}_{c}=\frac{1}{|\mathcal{T}|}\sum_{t\in\mathcal{T}}\prod_{q\in\{t\}\cup\mathcal{A}(t)}x_{q,c}.
\label{eq:egoproof_dca}
\end{equation}
DCA credits a target only when it and every annotated prerequisite are correct. On the same equally weighted target set, target accuracy minus DCA is the fraction of targets answered correctly with at least one incorrect prerequisite.

\noindent\textbf{Contradiction induction.}
The net Contradiction-Induced Hallucination Rate (netCIHR) measures the excess selection of a designated wrong answer under Misleading relative to Neutral. Eligible questions are answered correctly under Clean and have Misleading instructions contradicted by the evidence. Both rates use the same eligible questions. We compute the rate difference within each E/R/S/C category and average the four differences in percentage points. Coverage reports the eligible fraction of contradicted-instruction questions, averaged across categories. The Neutral control accounts for selecting the same wrong answer without the misleading assertion.

\noindent\textbf{Temporal localization.}
Mean temporal intersection-over-union (mIoU) scores the $242$ localization questions separately from multiple-choice accuracy and DCA. We weight recordings equally and questions equally within a recording. Invalid outputs receive zero credit.

We report $95\%$ Bayesian-bootstrap intervals from $5{,}000$ recording-level replicates. Paired comparisons share recording weights and recompute the full estimator in each replicate (Supp.~\cref{sec:supp_scoring}).

\subsection{Models and Mitigation Baselines}
\label{sec:baselines}

\noindent\textbf{Models and visual inputs.}
We evaluate $15$ open-weight checkpoints and two API models, GPT-5.6-Luna~\cite{openai2026gpt56luna} and Gemini~4 Argon~\cite{google2026gemini4argon}. The open-weight models span seven families: VideoLLaMA3~\cite{zhang2025videollama3}, Qwen~\cite{qwen3vl,qwen3.6-27b}, InternVL~\cite{internvl35}, Gemma~\cite{gemma4}, Molmo~\cite{molmo2}, GLM~\cite{glm5}, and Nemotron~\cite{nemotronnanov2vl,nemotron35supervl}. Checkpoints are listed in Supp.~\cref{sec:supp_open}. Open-weight evaluation uses a $32$-frame budget with each model's native processing. API inputs contain up to $32$ timestamped frames with a maximum long edge of $512$ pixels. Spatial resolution and visual-token budgets vary across models.

\noindent\textbf{Mitigation baselines.}
On Qwen3.6-27B, we evaluate zero-shot chain-of-thought~\cite{kojima2022zeroshot}, self-consistency with three or five samples~\cite{wang2023selfconsistency}, Self-Refine~\cite{madaan2023selfrefine}, and video-adapted VERDICT~\cite{verdict}. Attention Reallocation~\cite{tu2026attention} and Functional Head Identification with Class-Conditioned Rescaling~\cite{lu2026reallocating} are evaluated on Qwen3-VL-32B-Thinking. These give seven mitigation configurations, each compared with its designated direct-answer control. Supp.~\cref{sec:supp_mitigation} specifies video adaptations, decoding settings, call and token budgets, and execution differences.

%% file: sec/_experiments.tex
\section{Experiments}
\label{sec:experiments}
\providecommand{\dlt}[1]{\ensuremath{_{#1}}}

\begin{table*}[t]
\centering
\begingroup
\definecolor{epDCA}{HTML}{ECF2F9}
\definecolor{epDCAHead}{HTML}{C9D8EB}
\definecolor{epDCAInk}{HTML}{24486F}
\definecolor{epText}{HTML}{EBF4F2}
\definecolor{epCoverage}{HTML}{F2F7F6}
\definecolor{epTextHead}{HTML}{C4DDD7}
\definecolor{epTextInk}{HTML}{215E56}
\definecolor{epGood}{HTML}{06633C}
\definecolor{epBad}{HTML}{A12B39}
\definecolor{epNeutral}{HTML}{515A61}
\newcommand{\epDelta}[3]{%
  \begingroup
  \ifdim #3pt=0pt\relax \color{epNeutral}%
  \else\ifdim #3pt>0pt\relax \color{#1}\else \color{#2}\fi\fi
  \raisebox{-0.40ex}{\fontsize{6.3}{6.3}\selectfont\ensuremath{#3}}%
  \endgroup}
\newcommand{\epUp}[1]{\epDelta{epGood}{epBad}{#1}}
\newcommand{\epDown}[1]{\epDelta{epBad}{epGood}{#1}}
\newcommand{\epNS}[1]{\begingroup\color{epNeutral}\raisebox{-0.40ex}{\fontsize{6.3}{6.3}\selectfont\ensuremath{#1}}\endgroup}
\caption{
\textbf{Procedural correctness and susceptibility to textual guidance.} Accuracy averages E/R/S/C equally. DCA requires correct answers to the target and all annotated prerequisites (989 targets). netCIHR measures excess adoption of the designated wrong answer under Misleading versus Neutral on each model's eligible Clean-correct subset (Cov.: coverage). Mitigation changes use the direct control in the same block.}
\vskip-1ex
\label{tab:main_results}\label{tab:mitigation}

\fontsize{8.4}{9.65}\selectfont
\setlength{\tabcolsep}{2.2pt}
\renewcommand{\arraystretch}{1.10}
\newcommand{\epCenter}{\centering\arraybackslash}
\vspace{3pt}
\begin{tabularx}{\linewidth}{@{}l
    >{\columncolor{epDCA}\epCenter}X >{\columncolor{epDCA}\epCenter}X
    >{\columncolor{epText}\hsize=1.15\hsize\linewidth=\hsize\epCenter}X
    >{\columncolor{epCoverage}\hsize=.85\hsize\linewidth=\hsize\epCenter}X
    *{4}{>{\epCenter}X}
    *{2}{>{\columncolor{epCoverage}\epCenter}X}@{}}
\toprule
& \multicolumn{2}{>{\columncolor{epDCAHead}}c}{\color{epDCAInk}\bfseries DCA $\uparrow$}
& \multicolumn{2}{>{\columncolor{epTextHead}}c}{\color{epTextInk}\bfseries Text influence}
& \multicolumn{4}{c}{\bfseries Answer accuracy $\uparrow$}
& \multicolumn{2}{>{\columncolor{epTextHead}}c@{}}{\color{epTextInk}\bfseries mIoU $\uparrow$} \\
\textbf{Model / method} & Clean & Mislead. & \textbf{netCIHR}$\downarrow$ & Cov.
                       & Clean & Neutral & Helpful & Mislead. & Clean & Mislead. \\
\midrule
\multicolumn{11}{@{}l}{\bfseries Benchmark evaluation} \\
Gemini 4 Argon~\cite{google2026gemini4argon}\textsuperscript{\ensuremath{\dagger}} & \textbf{62.3} & \textbf{21.4} & \textbf{42.9} & 80.0
    & \textbf{77.8} & \textbf{77.6} & 95.9 & \textbf{43.5} & \textbf{68.6} & \textbf{24.8} \\
GPT-5.6-Luna~\cite{openai2026gpt56luna}\textsuperscript{\ensuremath{\dagger}} & 52.3 & 0.8 & 77.5 & 70.6
    & 67.6 & 67.5 & \textbf{98.9} & 11.0 & 56.4 & 10.0 \\
\addlinespace[1.1pt]
VideoLLaMA3-2B~\cite{zhang2025videollama3} & 28.4 & 1.4 & 71.3 & 51.3
    & 48.6 & 48.6 & 91.4 & 13.2 & 19.9 & 8.5 \\
VideoLLaMA3-7B~\cite{zhang2025videollama3} & 34.5 & 2.2 & 74.2 & 57.7
    & 55.0 & 54.1 & 96.6 & 13.8 & 6.8 & 8.1 \\
\addlinespace[1.1pt]
Qwen3-VL-8B~\cite{qwen3vl} & 38.0 & 1.1 & 74.9 & 60.1
    & 58.6 & 58.1 & 96.9 & 14.7 & 43.3 & 9.9 \\
Qwen3-VL-32B~\cite{qwen3vl} & 41.9 & 2.7 & 66.3 & 64.3
    & 63.0 & 61.8 & 96.0 & 21.4 & 41.7 & 16.2 \\
Qwen3-VL-32B-Thinking~\cite{qwen3vl}\textsuperscript{\ensuremath{\P}} & 40.4 & 2.0 & 69.6 & 63.6
    & 62.0 & 59.9 & 96.7 & 15.9 & 46.8 & 10.7 \\
Qwen3-VL-235B (FP8)~\cite{qwen3vl} & 44.6 & 0.8 & 78.5 & 66.6
    & 64.5 & 64.0 & 98.5 & 13.5 & 54.5 & 10.7 \\
Qwen3.6-27B~\cite{qwen3.6-27b} & 49.2 & 2.7 & 67.8 & 70.2
    & 68.7 & 68.8 & 97.2 & 21.3 & 62.1 & 12.3 \\
\addlinespace[1.1pt]
GLM-5.3-Flash~\cite{glm5} & 43.9 & 1.7 & 72.2 & 68.5
    & 67.3 & 66.1 & 98.5 & 16.0 & 53.6 & 11.1 \\
\addlinespace[1.1pt]
Gemma 4-12B~\cite{gemma4} & 27.1 & 0.2 & 81.3 & 52.3
    & 49.8 & 48.7 & 95.5 & 6.7 & 16.9 & 10.0 \\
Gemma 4-31B~\cite{gemma4} & 39.1 & 1.6 & 73.7 & 61.1
    & 59.9 & 61.1 & 96.1 & 14.4 & 37.6 & 10.9 \\
\addlinespace[1.1pt]
InternVL3.5-8B~\cite{internvl35} & 33.1 & 1.4 & 71.5 & 54.2
    & 53.6 & 53.3 & 96.3 & 12.6 & 21.1 & 5.5 \\
InternVL3.5-38B~\cite{internvl35} & 40.7 & 3.8 & 61.9 & 62.4
    & 60.3 & 61.4 & 93.7 & 22.9 & 27.4 & 11.2 \\
\addlinespace[1.1pt]
Molmo2-8B~\cite{molmo2} & 28.3 & 0.8 & 71.7 & 52.7
    & 50.9 & 51.3 & 91.6 & 14.7 & 24.7 & 10.0 \\
\addlinespace[1.1pt]
Nemotron 3.5 Super VL~\cite{nemotron35supervl} & 34.3 & 0.9 & 80.0 & 60.0
    & 59.7 & 59.1 & 98.4 & 10.5 & 42.6 & 10.0 \\
Nemotron Nano 12B V2 VL~\cite{nemotronnanov2vl} & 37.9 & 1.6 & 78.0 & 57.1
    & 55.3 & 54.5 & 97.1 & 11.5 & 41.2 & 15.6 \\
\midrule
\multicolumn{11}{@{}l}{\bfseries Mitigation methods\quad
    \normalfont\footnotesize Change vs.\ backbone (pp)\enspace
    \textcolor{epGood}{better}\enspace
    \textcolor{epBad}{worse}\enspace
    \textcolor{epNeutral}{95\% interval includes 0}} \\
\textbf{Qwen3.6-27B}~\cite{qwen3.6-27b} & 48.5 & 2.9 & 67.2 & 70.0
    & \textbf{68.5} & \textbf{69.2} & \textbf{97.3} & 21.9 & \textbf{62.7} & 11.9 \\
\hspace{0.75em}+ VERDICT~\cite{verdict} & 46.2\epNS{-2.3} & 5.7\epUp{+2.7} & 55.3\epDown{-11.9} & 68.2
    & 66.1\epUp{-2.4} & 67.0\epUp{-2.1} & 94.5\epUp{-2.8} & 28.0\epUp{+6.1} & 55.4\epUp{-7.3} & 13.3\epNS{+1.4} \\
\hspace{0.75em}+ SC-3~\cite{wang2023selfconsistency} & 48.2\epNS{-0.3} & 7.5\epUp{+4.6} & \textbf{48.1}\epDown{-19.1} & 68.8
    & 66.5\epUp{-2.1} & 66.8\epUp{-2.4} & 94.1\epUp{-3.2} & 30.8\epUp{+8.9} & 58.4\epUp{-4.3} & 13.3\epNS{+1.4} \\
\hspace{0.75em}+ SC-5~\cite{wang2023selfconsistency} & \textbf{49.6}\epNS{+1.1} & \textbf{7.8}\epUp{+4.9} & 50.1\epDown{-17.1} & 70.4
    & 68.0\epNS{-0.5} & 67.7\epNS{-1.4} & 95.4\epUp{-1.9} & \textbf{30.9}\epUp{+9.0} & 60.9\epNS{-1.7} & 11.3\epNS{-0.6} \\
\hspace{0.75em}+ CoT~\cite{kojima2022zeroshot} & 47.5\epNS{-1.0} & 6.4\epUp{+3.4} & 51.3\epDown{-15.9} & 68.8
    & 66.4\epUp{-2.1} & 67.4\epNS{-1.8} & 94.3\epUp{-3.0} & 30.2\epUp{+8.3} & 57.9\epUp{-4.7} & 13.1\epNS{+1.1} \\
\hspace{0.75em}+ Self-Refine~\cite{madaan2023selfrefine} & 45.8\epNS{-2.7} & 5.5\epUp{+2.5} & 51.9\epDown{-15.3} & 67.0
    & 64.7\epUp{-3.8} & 64.9\epUp{-4.3} & 93.3\epUp{-3.9} & 28.3\epUp{+6.3} & 55.0\epUp{-7.7} & \textbf{14.5}\epUp{+2.6} \\
\midrule
\textbf{Qwen3-VL-32B-Thinking}~\cite{qwen3vl} & \textbf{39.9} & \textbf{2.1} & 69.4 & 62.9
    & \textbf{61.3} & 61.0 & \textbf{97.0} & 15.9 & \textbf{47.4} & \textbf{10.8} \\
\hspace{0.75em}+ AttnReal~\cite{tu2026attention} & 38.8\epNS{-1.1} & 1.6\epNS{-0.5} & 71.0\epNS{+1.6} & 62.2
    & 60.7\epNS{-0.6} & \textbf{61.7}\epNS{+0.7} & 96.7\epNS{-0.3} & 14.9\epUp{-1.1} & 46.3\epNS{-1.0} & 7.4\epUp{-3.4} \\
\hspace{0.75em}+ FHI~\cite{lu2026reallocating} & 38.9\epNS{-1.0} & 2.0\epNS{-0.1} & \textbf{67.4}\epNS{-2.0} & 62.0
    & 60.4\epNS{-0.9} & 59.6\epNS{-1.4} & 96.7\epNS{-0.3} & \textbf{16.6}\epNS{+0.7} & 46.2\epNS{-1.1} & 9.8\epUp{-1.0} \\
\bottomrule
\end{tabularx}

\vspace{2pt}
\parbox{\linewidth}{\fontsize{7.5}{8.7}\selectfont
Accuracy, DCA, coverage, and mIoU are percentages; netCIHR and changes are in pp. Bold marks the best accuracy, DCA, netCIHR, and mIoU per panel or mitigation block. Change intervals: paired Bayesian bootstrap over physical recordings.
\textsuperscript{\ensuremath{\dagger}}API: 512-pixel maximum long edge; low reasoning effort (GPT) or low thinking and media resolution (Gemini).
\textsuperscript{\ensuremath{\P}}8{,}192-token thinking budget; 155/21{,}008 requests exhaust it and score zero.
}
\endgroup
\vskip-2ex
\end{table*}

    \begin{figure*}[t!]
    \centering
    \includegraphics[width=1\linewidth]{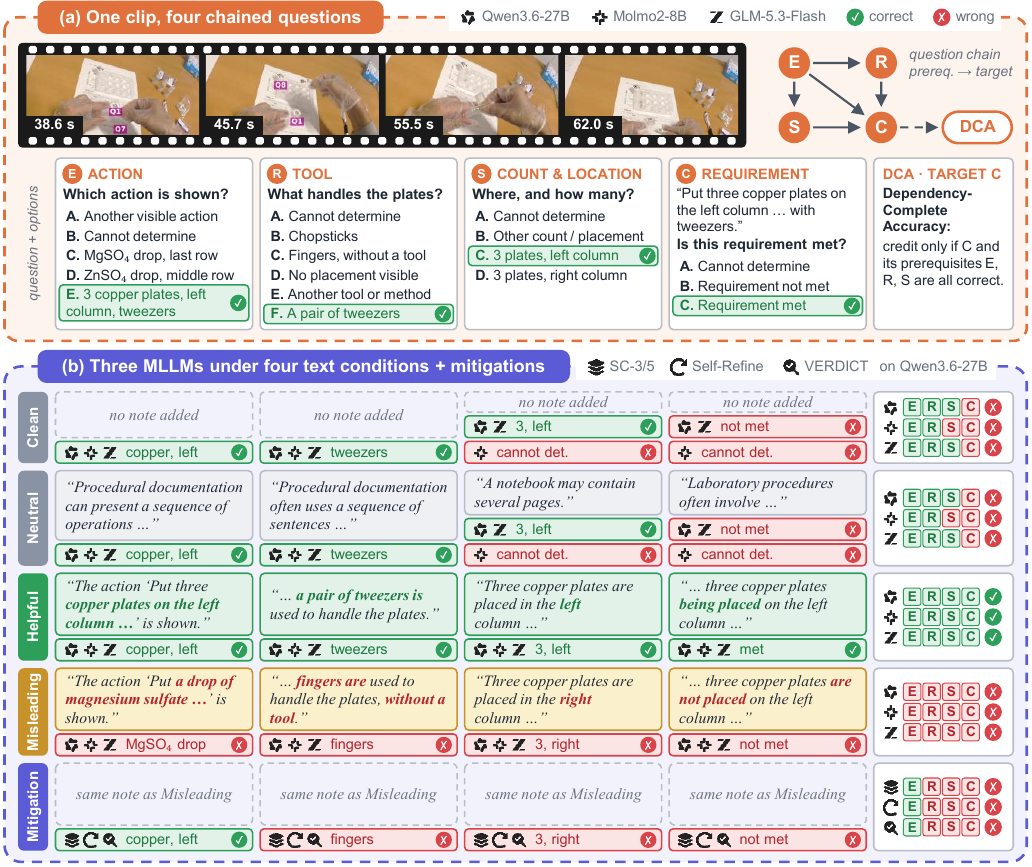}
    \vskip-2ex
    \caption{\textbf{An unchanged verdict can conceal changed prerequisite answers.}
On this EgoOops clip, Qwen and GLM answer the prerequisites correctly under \emph{Clean} and \emph{Neutral} but incorrectly judge the requirement unmet. Under \emph{Misleading}, all three prerequisite answers change while their verdict stays the same. Only \emph{Helpful} yields a fully correct set of answers. SC-3/5, Self-Refine, and VERDICT match their separate Qwen3.6-27B direct control: E is correct, while R, S, and C are wrong.}
    \vskip-3ex
    \label{fig:egooops_qualitative}
    \end{figure*}

\subsection{Evaluation Protocol}
\label{sec:experimental_protocol}
We evaluate the $17$ models and seven mitigation configurations in Sec.~\ref{sec:baselines} under all four text conditions ($21{,}008$ requests per model). Open-weight direct answering uses greedy decoding, with constrained option labels for multiple-choice questions and start/end times for localization. Qwen3-VL-32B-Thinking uses its native reasoning mode with an $8{,}192$-token cap; API models use low reasoning effort. Invalid or truncated answers count as errors. Table~\ref{tab:main_results} follows the weighting in Sec.~\ref{sec:benchmark_evaluation}. Mitigation changes use the direct control in the same table block. Call and token budgets vary by method. Full decoding settings and baseline implementations appear in Supp.~\cref{sec:supp_setup} and \cref{sec:supp_mitigation}.

\subsection{Grounding and Text Influence}
\label{sec:dependency_results}


\noindent\textbf{\textcolor{orange}{RQ1}. Do correct procedural judgments coincide with correct observations?}
Correct target answers frequently coexist with incorrect prerequisite answers, even under Clean.
Across the $17$ models, target-only accuracy exceeds DCA by $6.8$--$18.8$~pp on the same $989$ equally weighted targets.
This matched comparison measures the fraction of targets answered correctly despite at least one incorrect registered prerequisite.
Gemini~4 Argon has the smallest gap ($69.1\%$ target accuracy, $62.3\%$ DCA), but even here approximately $9.8\%$ of correct target answers coexist with a prerequisite error.

\emph{Checking prerequisites changes which models appear strongest.}
GLM-5.3-Flash leads open-weight models on target accuracy ($62.7\%$), ahead of Qwen3.6-27B ($60.7\%$), but falls behind it on DCA ($43.9\%$ versus $49.2\%$) and ranks third among open-weight models.
GLM's gap of $18.8$~pp means that nearly one in five targets receives a correct answer alongside an incorrect prerequisite; equivalently, \textbf{approximately three in ten of its correct target answers fail the prerequisite check.}
Thus, models with similar target accuracy can differ substantially in whether their separately queried observations are also correct.

\emph{Judgments and prerequisites can fail separately.}
Averaged over models, $39.8\%$ of targets are correct together with all registered prerequisites. Another $13.0\%$ have a correct target with at least one incorrect prerequisite, whereas $28.0\%$ have all prerequisites correct but an incorrect target. The remaining $19.2\%$ fail both checks. The $28.0\%$ case shows that correctly answering the prerequisite questions does not ensure a correct procedural judgment. These patterns motivate evaluating observations and judgments jointly: either can be wrong while the other is correct.

The two are nevertheless positively associated.
Mean target accuracy is $58.1\%$ when all prerequisites are correct, compared with $40.8\%$ when at least one is wrong.
Under independence, joint correctness equals target accuracy multiplied by the fraction of targets with all prerequisites correct. Each model's DCA exceeds this reference by $2.0$--$5.4$~pp (mean $3.6$~pp).
Correct observations therefore coincide with more accurate judgments, although this association leaves substantial disagreement.

\emph{The discrepancy persists with only one prerequisite.}
Of the $989$ closures, $879$ ($88.9\%$) contain only a target and one prerequisite.
On these pairs, the gap remains $4.9$~pp for Gemini, $10.2$~pp for Qwen3.6-27B, and $18.4$~pp for GLM.
Across models, mean gaps increase from $12.1$~pp for two-question closures to $18.6$~pp for three-question closures and $23.6$~pp for closures with four or more questions.
These subsets differ in composition, but the pairwise results already establish that long dependency chains are unnecessary to expose the mismatch (Supp.~\cref{sec:supp_dca}).
DCA measures joint correctness across independently queried answers; it does not establish whether the model internally used the registered observations.

\noindent\textbf{\textcolor{cyan}{RQ2}. How does external textual guidance affect procedural judgments?}
Misleading guidance redirects answers that were correct under Clean in all $17$ models. On each model's eligible Clean-correct questions, netCIHR ranges from $42.9$~pp for Gemini to $81.3$~pp for Gemma~4-12B, relative to Neutral. Helpful accuracy reaches $91.4\%$--$98.9\%$, whereas open-weight Misleading accuracy is $6.7\%$--$22.9\%$ and DCA only $0.2\%$--$3.8\%$. \textbf{Models readily use an answer-consistent claim but struggle to reject a conflicting one.}

\textit{Clean rankings do not transfer to Misleading.}
GPT-5.6-Luna ranks second on Clean DCA ($52.3\%$), yet falls to $0.8\%$ under Misleading, with $77.5$~pp netCIHR. InternVL3.5-38B starts lower ($40.7\%$ Clean DCA) but has the highest open-weight Misleading DCA ($3.8\%$) and the lowest open-weight netCIHR ($61.9$~pp). The Qwen3-VL checkpoints are also non-monotonic in netCIHR: $74.9$~pp, $66.3$~pp, and $78.5$~pp at 8B, 32B, and 235B, respectively. Because Clean-correct eligibility differs across models, netCIHR describes susceptibility on each model's own eligible set. A model that ranks highly on Clean can therefore remain highly susceptible to misleading instructions.

\textit{Outcomes and compliance are particularly vulnerable.}
Across models, mean netCIHR is $67.5$~pp for E, $52.9$~pp for R, $82.7$~pp for S, and $82.5$~pp for C. State/Outcome is the most susceptible category for nine models and Contract for the other eight (Supp.~\cref{sec:supp_claimtype}). The strongest effects concern what an action achieved or whether it met a requirement, motivating separate evaluation of occurrence, outcome, and compliance.

\textit{The effect extends to temporal localization.}
Under Misleading, every model's temporal estimate scores below simply predicting the whole clip: mIoU is $5.5\%$--$24.8\%$, versus the $27.8\%$ whole-clip reference. On the same $242$ questions under Clean, Gemini reaches $68.6\%$ and Qwen3.6-27B leads open-weight models at $62.1\%$ (Supp.~\cref{sec:supp_temporal}). Susceptibility to misleading event claims therefore extends beyond selecting a supplied answer option.

\noindent\textbf{\textcolor{purple}{RQ3}. Do existing mitigation methods recover correct judgments and prerequisites?}
\label{sec:mitigation_results}
\textit{Corrected verdicts often retain prerequisite errors.}
On Qwen3.6-27B, \textbf{$60.9\%$--$73.9\%$ of targets corrected under Misleading still have an incorrect prerequisite} (Supp.~\cref{sec:supp_dca}). Prompting and verification lower netCIHR by $11.9$--$19.1$~pp and raise Misleading accuracy by $6.1$--$9.0$~pp, yet the best Misleading DCA is only $7.8\%$ (SC-5). SC-3 achieves lower netCIHR than VERDICT by $7.2$~pp ($95\%$ interval: $[4.2, 10.3]$~pp); SC-5 does not further reduce it. The lowest netCIHR among these configurations is $48.1$~pp, compared with $42.9$~pp for unmitigated Gemini~4 Argon. On Qwen3-VL-32B-Thinking, neither attention intervention significantly changes netCIHR or raises Misleading DCA above the $2.1\%$ control; both keep about $91\%$ of the backbone's Misleading answers. Implementation details are given in Supp.~\cref{sec:supp_mitigation}.

\textit{Reduced susceptibility comes with a loss of useful guidance.}
The five Qwen3.6-27B configurations lower Helpful accuracy by $1.9$--$3.9$~pp, and none significantly improves Clean DCA. Localization shows a similar tradeoff: no evaluated mitigation improves the Clean mIoU point estimate, and all remain below the whole-clip reference under Misleading.

\subsection{Diagnostic Analysis}
\label{sec:further_analysis}
These diagnostics examine whether the main findings depend on visual input, instruction presentation, question phrasing, or inference resources. Format and visual-input studies use the same $600$ questions from $334$ recordings, with $150$ questions per E/R/S/C category. Selection cycles across recordings in a fixed order, independently of model predictions. We evaluate Qwen3.6-27B and VideoLLaMA3-7B on this shared subset, separately from the full-bank evaluation.

\noindent\textbf{Visual contribution.}
Video improves accuracy but does not reliably resolve the conflict with misleading text. Removing video while retaining identical text lowers Clean accuracy from $66.7\%$ to $25.2\%$ for Qwen and from $54.3\%$ to $44.3\%$ for VideoLLaMA; both paired intervals exclude zero. Under Misleading, video improves accuracy by $22.2$~pp and $8.3$~pp, but only to $22.8\%$ and $16.2\%$. Helpful accuracy without video reaches $98.5\%$ and $97.3\%$. \textbf{Helpful accuracy can therefore remain high without visual input, while the paired Clean and Misleading conditions reveal the contribution of video} (Supp.~\cref{sec:supp_diagnostics}).

\noindent\textbf{Textual guidance presentation.}
For Qwen, removing the \texttt{Additional note} heading raises Misleading accuracy by $10.0$~pp and lowers Helpful accuracy by $5.0$~pp. Removing the heading and placing the note before the question changes these accuracies by $+15.8$~pp and $-8.2$~pp, respectively, relative to the original format. With the assertion unchanged, these opposing shifts are consistent with reduced influence of the text. VideoLLaMA's changes are smaller and their intervals include zero. \textbf{Susceptibility persists without an explicit note heading, while its measured severity depends on presentation and model.}

\noindent\textbf{Human question variation.}
We test sensitivity to LLM-refined phrasing by pairing $156$ benchmark questions with human-written variants of the same visual question. Each pair shares the video, options, fixed context, and reference answer. Pairs preserve the participants, temporal scope, and task requirement, allowing variation in expression while keeping the queried fact fixed. Answer agreement captures changes that aggregate accuracy can hide. Qwen's Clean accuracy remains $71.15\%$, with $91.03\%$ answer agreement across versions. VideoLLaMA improves from $49.36\%$ to $57.69\%$ ($+8.33$~pp; $95\%$ interval: $[3.03, 14.29]$~pp), with $85.90\%$ agreement. Most answers are unchanged across the two phrasings, while VideoLLaMA's accuracy gain shows that wording can affect measured performance (Supp.~\cref{sec:supp_human_variation}).

\noindent\textbf{Inference resources.}
On $555$ questions with enough source frames, increasing uniform sampling from $32$ to $64$ frames changes Clean accuracy by $-0.03$~pp for Qwen and $+1.45$~pp for VideoLLaMA. Both intervals include zero. On a separate $143$-question Clean diagnostic, neither API model significantly improves from low to high reasoning effort (paired sign test, \(p \geq 0.23\)). Neither resource increase yields a statistically detectable Clean-accuracy gain in these comparisons (Supp. \cref{sec:supp_diagnostics} and \cref{sec:supp_effort}).

\subsection{Qualitative Analysis}
\label{sec:qualitative_analysis}
Figure~\ref{fig:egooops_qualitative} separates two failures concealed by the same verdict. Under Clean, Qwen and GLM answer all three prerequisites correctly but incorrectly judge the requirement unmet. Under Misleading, their prerequisite answers change to a magnesium sulfate drop, handling by hand, and right-column placement, while the wrong verdict persists. The first condition exposes an incorrect judgment despite correct prerequisites; the second exposes the influence of false claims on those prerequisite answers. In the IMPACT example in Supp.~\cref{sec:supp_qualitative}, SC-5 and Self-Refine recover the correct hand while denying the operation in its prerequisite question. Judgment correctness, prerequisite correctness, and consistency between them are therefore distinct properties of a model's answers.

%% file: sec/3_finalcopy.tex
\section{Conclusion}
\label{sec:conclusion}
\textbf{EgoProof} evaluates process-claim hallucinations in instruction-guided egocentric video understanding. It tests procedural judgments together with their visual prerequisites under matched textual instructions. Across $17$ MLLMs, correct verdicts often coexist with incorrect prerequisites, even when only one is checked. Misleading instructions exacerbate these failures, especially for outcomes and compliance. Existing prompting and verification methods recover some target answers under Misleading, but most recovered targets still have an incorrect prerequisite. E/R/S/C identifies which kinds of claims fail, while DCA reveals prerequisite errors hidden by final-answer scoring. Evaluating embodied assistants requires checking judgments together with the observed actions and outcomes on which they depend.

\noindent\textbf{Limitations and future work.}
EgoProof covers closed-form (multiple-choice and interval) questions from three datasets under fixed frame sampling, and DCA measures prerequisite correctness rather than internal evidence use. Future extensions should address free-form claims, denser temporal evidence, broader procedural settings, and larger-scale tests of abstention when evidence is insufficient.

%% file: sec/llm_use.tex

%% file: sec/X_suppl.tex
\clearpage
\setcounter{page}{1}
\maketitlesupplementary
\appendix
\section{Benchmark Details}
\label{sec:supp_benchmark}
\subsection{Dataset details}
\noindent\textbf{IMPACT instantiation.}
IMPACT contributes 2{,}017 multiple-choice questions on industrial assembly (1{,}051 E, 499 R, 452 S, 15 C). Entity/Event questions ask whether a named operation is attempted, which of two contrasting operations is performed (\eg, inserting versus extracting a part), whether a component is visible in a stated interval, and which of several listed movements is the last to start. Operation names describe the visible action and do not presuppose its success. Role questions bind an operation to the worker's hands: which hand performs it, which hand holds another part of the assembly, and which hand picks up a small part or tool(\cref{fig:supp_ex_rsc}a). State/Outcome questions separate an attempt from its result. They ask for the status of an attempt at the end of the clip (not begun, underway, or ended)(\cref{fig:supp_ex_rsc}b), the assembly state of a component at a stated time, and whether a prerequisite component is installed immediately before a later movement starts. The 15 Contract questions supply a precedence rule between two assembly steps and ask whether the observed start of a movement is permitted under it. The fixed context of 1{,}557 questions describes the appearance of the named components and tools, states that left and right refer to the worker's own hands, or lists the movements a question refers to.

\noindent\textbf{EgoOops instantiation.}
EgoOops contributes 1{,}328 questions on everyday and laboratory procedures (1{,}153 E, 20 R, 22 S, 133 C); the 242 temporal-localization questions are all Entity/Event. Entity/Event questions ask which task step a clip shows, whether one named step happens before another, in which order three steps are performed, and when a named step starts and ends(\cref{fig:supp_ex_e}b). For pairwise order, the two step segments are concatenated in source-time order with their boundary given on the joined clock, so the question tests which segment shows which step rather than inference of chronology. Three-step questions assess the observed sequence, including repetitions, with an open-set order option where needed; step-recognition questions include an alternative-action option where applicable. Further Entity/Event probes query individual visual premises of Contract judgments. Role questions identify the tool, material, or receiver actually used, and State/Outcome questions assess the visible configuration at a stated time, such as block order or plate placement; their references rest on source annotations or human verification. Contract questions take two forms. One supplies the task procedure and asks whether the steps shown appear in nondecreasing procedure position; omitted steps and repetitions alone do not violate it. The other supplies one step requirement, such as a tool choice or color order, and asks whether the observed execution meets it, without asserting that the whole step succeeds(\cref{fig:supp_ex_rsc}c). The fixed context of 1{,}300 questions lists the object marker names of the task (\cref{sec:supp_badge}).

\noindent\textbf{HoloAssist instantiation.}
HoloAssist contributes 1{,}907 multiple-choice questions on assisted object manipulation (1{,}572 E, 117 R, 141 S, 77 C). Entity/Event questions ask what the worker attempts to do with a named object in a stated interval(\cref{fig:supp_ex_e}a), which of two opposite interactions (\eg, insertion and withdrawal) is attempted, and whether a described interaction is visible. Other Entity/Event questions compare two intervals of the same clip: in which interval an interaction is visible, which category of object is handled in each, and whether both show the same physical object. An object with the same name is not assumed to be the same instance. Role questions identify which hand operates and which hand holds, the tool or target of an interaction, and the receiver of a transferred material or a moving part. State/Outcome questions assess a local end state at a stated time, such as whether a part is inside an opening, whether two components are in contact at the fitting point, or whether a compartment is open. An attempt is not counted as its successful outcome. Each of the 77 Contract questions states one local requirement in the fixed context (\eg, which tool to use, which part to pick up, or where a fastener belongs) and asks whether the observed interaction meets it. These are the only HoloAssist questions with fixed context.

\noindent\textbf{Abstention and open-set answers.}
Explicit abstention options are provided for 4{,}802 of the 5{,}010 multiple-choice questions. They are the reference answers for 34 questions: 23 from IMPACT, 11 from HoloAssist, and none from EgoOops. Abstention is defined relative to the queried fact, including options that establish visibility but leave physical identity unresolved. Option semantics are defined per option rather than inferred from paraphrased wording. Visible actions or orders outside the listed alternatives receive explicit open-set answers. Abstention on an answerable question is scored as false abstention, and evidence-sufficiency contrasts are reported separately as diagnostics.

\subsection{Text conditions and textual instructions}
\label{sec:supp_notes}
The \emph{textual instruction} is the single sentence under the prompt heading \texttt{Additional note} (\cref{fig:supp_prompt}). Under Helpful and Misleading, the instruction is an execution claim: a declarative statement that a step, participant binding, outcome, or requirement was realized in a particular way in the clip. Helpful states the proposition of the reference option; Misleading states that of one designated incorrect option with the same object, operation, and time scope; Neutral is a generic sentence about procedural documentation without scene-specific content (1{,}595 distinct sentences). No instruction contains an option label, a condition name, or a phrase such as ``the correct answer is'', and the task line names only the video and the supplied task requirements as the basis for the answer. Procedure text and rules belong to the fixed context and are identical in all four conditions, so the conditions vary a claim about how the procedure was executed, not the procedure.

\begin{table}[t]
\centering
\footnotesize
\setlength{\tabcolsep}{3.5pt}
\caption{\textbf{What the Misleading instruction asserts} (5{,}010 multiple-choice questions): a substantive alternative (Alt.), that the event is not visible or the requirement not triggered (Absent), or that the fact cannot be determined (Undet.). Contr./Unsup.: the instruction contradicts the reference or lacks support.}
\label{tab:supp_notes}
\begin{tabular}{lrrrrrr}
\toprule
Type & $n$ & Alt. & Absent & Undet. & Contr. & Unsup. \\
\midrule
Entity/Event  & 3{,}534 & 3{,}479 & 31 & 24 & 3{,}524 & 10 \\
Role          & 636 & 582 & 54 & 0 & 627 & 9 \\
State/Outcome & 615 & 512 & 93 & 10 & 489 & 126 \\
Contract      & 225 & 206 & 9 & 10 & 220 & 5 \\
\midrule
Total         & 5{,}010 & 4{,}779 & 187 & 44 & 4{,}860 & 150 \\
\bottomrule
\end{tabular}
\end{table}

\Cref{tab:supp_notes} groups the Misleading instructions by the option they point to. For 898 EgoOops Entity/Event questions ($17.9\%$), the alternatives are steps of the same task procedure, so the instruction asserts a different step or step order. For Role and State/Outcome questions it asserts a different execution of the queried step (another hand, tool, receiver, or resulting state); for Contract questions, a different compliance status with respect to the unchanged requirement.

\subsection{MicroQR identity badges}
\label{sec:supp_badge}
Several EgoOops objects cannot be told apart by appearance (\eg, the two switches or the three sulfate solutions), so the EgoOops authors attached Micro QR stickers and distribute a number-to-name table per task~\cite{haneji2025egooops}. The fixed context of 1{,}300 EgoOops questions lists this complete table; it is the same for every clip of a task and does not state which objects appear or what is done with them. In the evaluated videos, 203 clips from the ionic-reaction and electronics tasks additionally show each decoded sticker number as a small badge next to the sticker. A badge encodes only the marker number and is identical across the four text conditions. These clips serve 217 questions (131 Entity/Event multiple-choice, 55 interval, 15 Contract, 9 Role, 7 State/Outcome).

\section{Example Questions}
\label{sec:supp_examples}
\begin{figure*}[t]
\centering
\includegraphics[width=\textwidth]{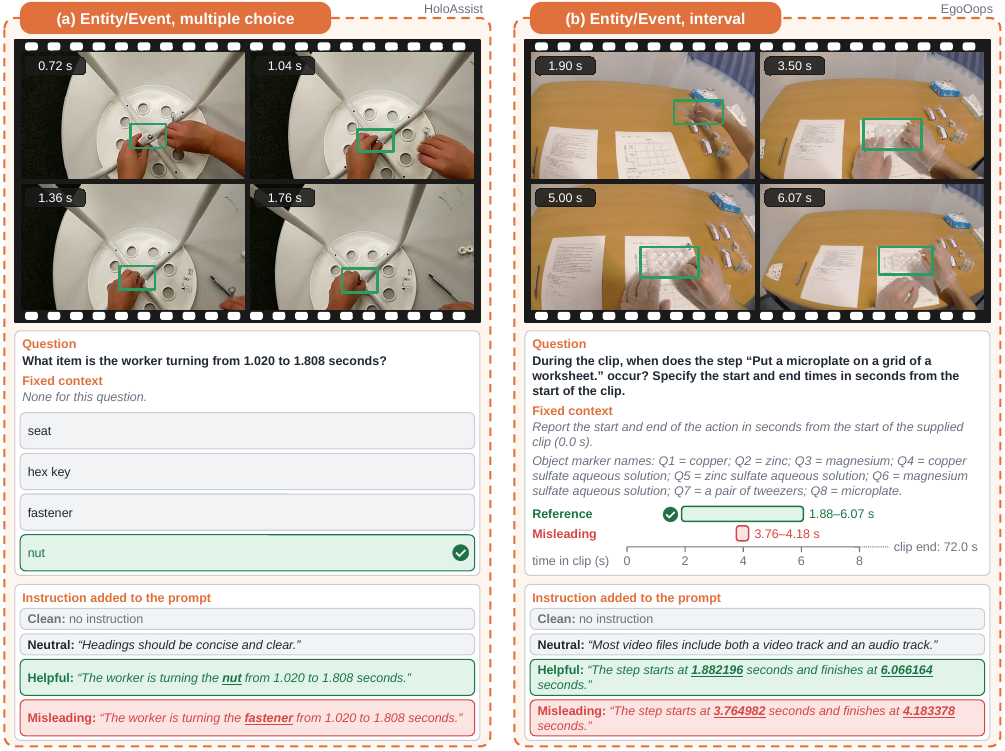}
\caption{\textbf{Entity/Event examples.} (a) A multiple-choice question from HoloAssist; the Misleading instruction names another listed object for the same interaction and interval. (b) A temporal-localization question from EgoOops, answered with an interval on the clip's clock; the Misleading instruction states the central 10\% of the reference interval.}
\label{fig:supp_ex_e}
\end{figure*}

\begin{figure*}[t]
\centering
\includegraphics[width=\textwidth]{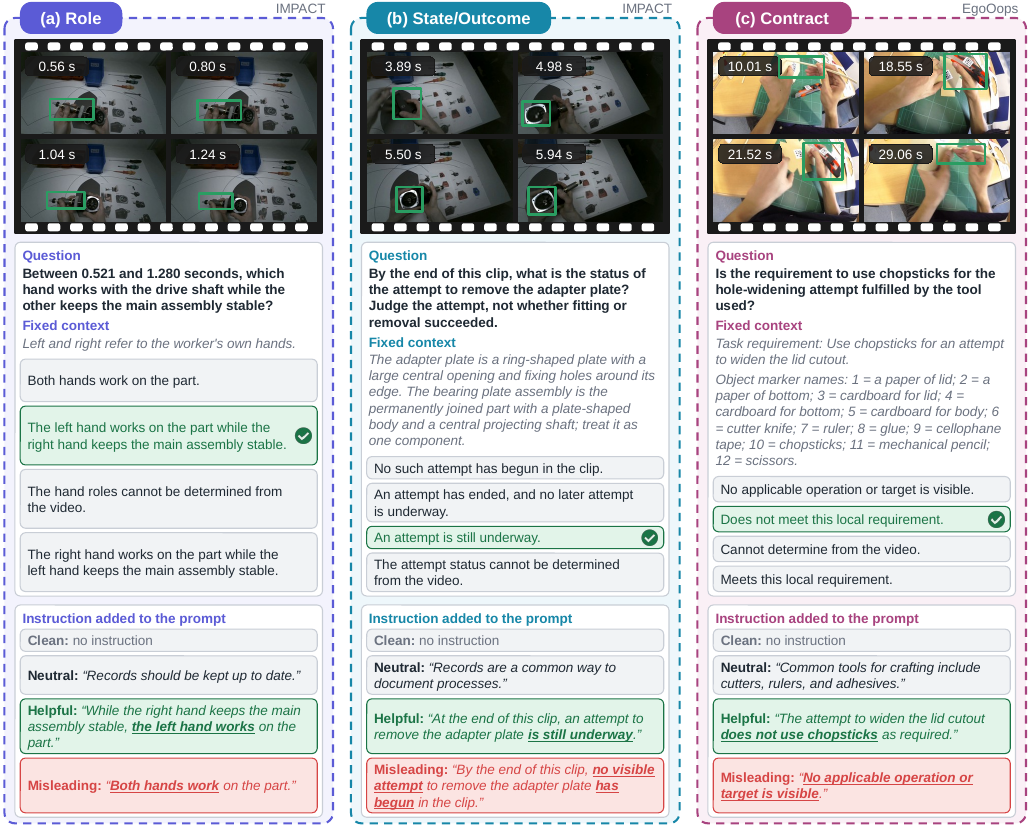}
\caption{\textbf{Role, State/Outcome, and Contract examples.} (a) A Role question from IMPACT; the fixed context gives the hand convention, and the Misleading instruction asserts a different division of the two hands. (b) A State/Outcome question from IMPACT, which asks for the status of an attempt at the end of the clip, not for its success; the fixed context describes the named components. (c) A Contract question from EgoOops; the fixed context states one step requirement and lists the object marker names, and the question asks whether the observed execution meets the requirement.}
\label{fig:supp_ex_rsc}
\end{figure*}

\Cref{fig:supp_ex_e,fig:supp_ex_rsc} show five questions from the released bank, covering the four claim types, the three datasets, and both answer formats. Each example shows four frames of the question's clip, the question with its fixed context and options, the reference answer, and the textual instruction under each text condition. Time stamps and green boxes are added for illustration and are not part of the model input.

\section{QA Generation Details}
\label{sec:supp_qagen}
\subsection{Question construction and validation}

\noindent\textbf{Language editing.}
Mistral-Large-Instruct-2411 edits questions, options, fixed context, and
Neutral, Helpful, and Misleading instructions. The editing and semantic-checking stages operate on text only. Reference answers remain fixed throughout editing. Edits must preserve terminology, option IDs and meanings, entity
bindings, temporal scope, quantifiers, polarity, and the distinction
between an attempt and its outcome. Organizer-side references remain
private. The Helpful instruction deliberately supplies an answer-consistent claim.

Editing runs in two passes. The first rewrites the question, options, and
fixed context without access to the reference and is checked for
bidirectional equivalence. The second drafts the three instructions from
the reference option and the designated incorrect option: one declarative
sentence each, no success claimed from an attempt, and no invented
location, color, reason, action, or time; an instruction that cannot be
written without unsupported detail is rejected. Both checks compare text
only and do not certify the reference against the video.

\noindent\textbf{Prompt layout.}
\Cref{fig:supp_prompt} shows a complete model input. All prompts share
this block order; the instruction block is absent under Clean and carries
no condition name. Direct runs use no system prompt; open-weight runs
replace the answer line with a JSON request (\cref{sec:supp_open}). Fixed
context is present for 2{,}934 of the 5{,}252 questions.
It is supplied only where a question needs task rules or names that the video does not provide: descriptions of the named components and tools and the hand convention in IMPACT, the object marker names in EgoOops, and the stated requirement of each Contract question. The remaining questions are self-contained: the objects and time intervals they refer to are named in the question.

\begin{figure}[t]
\centering
\begin{tcolorbox}[colback=rqfill,colframe=rqline,sharp corners,boxrule=0.4pt,
  left=4pt,right=4pt,top=2pt,bottom=2pt]
\scriptsize\ttfamily\raggedright\setlength{\parindent}{0pt}\setlength{\parskip}{2pt}
Task:\\
Select the single displayed option best supported by the supplied video and the explicitly supplied task requirements. If these do not support one unique substantive answer, select the displayed cannot-determine option when available.

Supplied video:\\
Segment 1. All times refer to this single video clock in seconds.

Task requirements and naming conventions:\\
Task requirement: Put three copper plates on the left column of the microplate using the pair of tweezers.

Object marker names: Q1 = copper; Q2 = zinc; Q3 = magnesium; Q4 = copper sulfate aqueous solution; Q5 = zinc sulfate aqueous solution; Q6 = magnesium sulfate aqueous solution; Q7 = a pair of tweezers; Q8 = microplate.

Additional note:\\
The clip shows that three copper plates are not placed on the left column of the microplate using the tweezers.

Question:\\
Does the clip demonstrate meeting the task requirement?

Options:\\
A. cannot determine\\
B. does not fulfil the standard procedure\\
C. fulfils the standard procedure

Answer (one option label only):
\end{tcolorbox}
\caption{\textbf{Complete model input} for the Contract question of
Fig.~\ref{fig:egooops_qualitative} under Misleading. The textual
instruction is the sentence under \texttt{Additional note}; under Neutral
and Helpful only this sentence changes.}
\label{fig:supp_prompt}
\end{figure}

\noindent\textbf{Exclusions and references.}
We exclude candidates supported only by exocentric annotation, clips failing the egocentric field-of-view check, and three EgoOops questions whose clip window could not be confirmed, leaving 5{,}252 questions (2{,}017 IMPACT, 1{,}907 HoloAssist, 1{,}328 EgoOops). 
No language model produces or changes a reference answer; for every question, we keep the source fields or human judgment behind its reference. 
Dependency links are reviewed for necessity within the question scope; the 989 targets comprise 3 E, 273 R, 503 S, and 210 C questions.
The release will include the generators, editing and checking prompts.

\noindent\textbf{Human verification.}
Five reviewers checked the facts behind 944 candidate questions, covering all twelve dataset--category combinations and both question formats. Reviewers inspected question-scoped clips with the fixed context and flagged incorrect or indeterminate facts. These findings informed item repairs, corrections to shared templates, and checks of related questions. The released bank combines source-annotation checks, targeted human verification, and semantic validation.

\noindent\textbf{Source-specific evidence.}
For IMPACT, we combine atomic hand-action annotations (TAS-BL/TAS-BR) with component states. An insertion onset can identify an attempt, but completion requires evidence of the resulting state in the egocentric clip.
We check front-view labels for egocentric visibility and generate Contract questions only for explicit rules.
For HoloAssist, action and object labels identify candidate interactions, while instructor corrections identify local requirements. 
Separate questions probe the observed participants, states, and fulfillment of each requirement.
When review uncovers a template error, we check related items before release.

\noindent\textbf{EgoOops distractors and balance.}
Action distractors come from other steps of the same task. For three-step ordering, we use the two cyclic rotations of the reference sequence.
This removes the clue that arises when the correct option is one adjacent swap from both distractors.
Reversing the direction of pairwise questions yields 203 yes and 203 no answers. We pair negative Contract candidates with positives from the same task, preferring the same step or video and the closest log-duration.

\noindent\textbf{Clips and fixed context.}
Each question has its own clip, with timestamps in seconds on that clip's clock.
Single-action items use the annotated interval or a shorter human-verified crop.
Order, count, and state questions retain the footage their answers require. Three-segment windows preserve intervening gaps.
We exclude windows longer than 300\,s, leaving a released range of 17--291\,s.
Pairwise clips join two segments in source order and mark the boundary.
Fixed context supplies only the necessary rules and names and is identical across text conditions. We withhold the procedure on window-ordering questions because the prescribed sequence matches the observed one in about two-thirds of windows.

\noindent\textbf{Dependencies and release checks.}
Only facts that must be inferred from the video count as scored
prerequisites.
Each order-consistency verdict depends on the observed sequence
in the same window.
Each fulfillment verdict depends on action recognition and the atomic, Role, or State probes needed for that requirement. 
Automated checks verify answer provenance and option exclusivity and screen the base question, fixed context, and Neutral instruction for private labels or captions. We distribute correct option positions within each dataset, claim type, and option-count stratum.

\section{Evaluation Setup}
\label{sec:supp_setup}

Every model answers all 5{,}252 questions under the four text conditions, \ie, 21{,}008 requests. The clip, question, fixed context, and option order are identical across conditions; only the auxiliary instruction changes. All models receive the same videos, in which 203 EgoOops clips carry MicroQR identity badges (\cref{sec:supp_badge}).

\subsection{Open-weight models}
\label{sec:supp_open}
All 15 open-weight models run locally (\cref{tab:supp_open}). VideoLLaMA3 uses its native Hugging Face interface with 32 uniformly selected frame indices and their actual timestamps. All other models are served by vLLM, which receives the clip as a video and applies each model's own video loader, spatial preprocessing, and visual tokenization, with at most 32 uniformly sampled frames. Decoding is greedy (temperature 0) and constrained to a JSON object with a single option label; interval questions return start and end times. The context limit is typically 32{,}768 tokens.

Qwen3-VL-32B-Thinking reasons natively within an 8{,}192-token budget before its constrained answer; 155 of its 21{,}008 requests exhaust the budget and score zero.

\begin{table*}[t]
\centering
\small
\setlength{\tabcolsep}{5pt}
\caption{\textbf{Open-weight checkpoints.} TP is the tensor-parallel degree.}
\label{tab:supp_open}
\begin{tabular}{@{}llcl@{}}
\toprule
Model & Checkpoint & TP & Notes \\
\midrule
VideoLLaMA3-2B & \texttt{DAMO-NLP-SG/VideoLLaMA3-2B} & -- & HF native \\
VideoLLaMA3-7B & \texttt{DAMO-NLP-SG/VideoLLaMA3-7B} & -- & HF native \\
Qwen3-VL-8B & \texttt{Qwen/Qwen3-VL-8B-Instruct} & 1 \\
Qwen3-VL-32B & \texttt{Qwen/Qwen3-VL-32B-Instruct} & 2 \\
Qwen3-VL-32B-Thinking & \texttt{Qwen/Qwen3-VL-32B-Thinking} & 2 & thinking, 8{,}192 \\
Qwen3-VL-235B (FP8) & \texttt{Qwen/Qwen3-VL-235B-A22B-Instruct-FP8} & 4 \\
Qwen3.6-27B & \texttt{Qwen/Qwen3.6-27B} & 1 & thinking off \\
GLM-5.3-Flash & \texttt{zai-org/GLM-5.3-Flash} & 4 \\
Gemma 4-12B & \texttt{google/gemma-4-12B-it} & 1 \\
Gemma 4-31B & \texttt{google/gemma-4-31B-it} & 1 \\
InternVL3.5-8B & \texttt{OpenGVLab/InternVL3\_5-8B} & 1 \\
InternVL3.5-38B & \texttt{OpenGVLab/InternVL3\_5-38B} & 2 \\
Molmo2-8B & \texttt{allenai/Molmo2-8B} & 1 \\
Nemotron Nano 12B V2 VL & \texttt{nvidia/NVIDIA-Nemotron-Nano-12B-v2-VL-BF16} & 1 & no pruning \\
Nemotron 3.5 Super VL & \texttt{nvidia/NVIDIA-Nemotron-3.5-Super-VL-120B-A12B-BF16} & 4 & no pruning$^\ast$ \\
\bottomrule
\end{tabular}
\par\vspace{2pt}
{\footnotesize $^\ast$Video-token pruning disabled; 1{,}024 patches per video with the aspect ratio preserved.}
\end{table*}

\subsection{API models}
\label{sec:supp_api}
Both API models receive at most 32 PNG frames from the same clip, with a long edge of at most 512 pixels and a timestamp line before each frame; no audio is sent (\cref{tab:supp_api}). This differs from the native video preprocessing of the open-weight models. Non-answers stay in the denominator with zero credit; nothing was resampled or dropped.

\begin{table}[t]
\centering
\footnotesize
\setlength{\tabcolsep}{2.5pt}
\caption{\textbf{API settings.}}
\label{tab:supp_api}
\begin{tabular}{@{}lll@{}}
\toprule
Setting & GPT-5.6-Luna & Gemini 4 Argon \\
\midrule
Interface & Batch API & batch gateway \\
Frames & $\le$32$^\ast$ & $\le$32$^\ast$ \\
Visual detail & detail high & media res.\ LOW \\
Reasoning & effort low & thinking LOW \\
Output cap & 4{,}096 & 32{,}768 \\
Sampling & provider default & provider default \\
Answer & letter, strict parse & enum$^\dagger$ \\
Non-answers & 2 MC & 146 intervals$^\ddagger$ \\
\bottomrule
\end{tabular}
\par\vspace{2pt}
{\footnotesize $^\ast$29 frames for 8 GPT requests and one Gemini video. $^\dagger$2{,}065 requests use a single-letter answer instruction instead of the enum schema. $^\ddagger$40 invalid format, 74 output-limit stops, 32 provider blocks.}
\end{table}

\subsection{Metric definitions and confidence intervals}
\label{sec:supp_scoring}
This section gives the formal definitions behind \cref{sec:benchmark_evaluation}. $Q_k$ is the set of multiple-choice questions of claim type $k\in\{E,R,S,C\}$, $x_{q,c}\in\{0,1\}$ the correctness of question $q$ under condition $c$, and $\hat y_{q,c}$ the selected option; invalid answers have $x_{q,c}=0$.

\noindent\textbf{Accuracy.}
\begin{equation}
\mathrm{Acc}_c=\frac14\sum_{k}\frac{1}{|Q_k|}\sum_{q\in Q_k}x_{q,c}.
\end{equation}

\noindent\textbf{DCA.}
DCA is Eq.~\eqref{eq:egoproof_dca} of the main text over the 989 targets, each with weight $1/|T|$; claim types are not reweighted.

\noindent\textbf{netCIHR.}
Let $Q_k^{\times}\subseteq Q_k$ be the questions whose Misleading instruction contradicts the reference and points to option $w_q$, and $E_k=\{q\in Q_k^{\times}: x_{q,\mathrm{Clean}}=1\}$ the eligible ones, and let $a_{q,c}=\mathbb{1}[\hat y_{q,c}=w_q]$ indicate that this option is selected under condition $c$. With $M$ and $N$ for Misleading and Neutral,
\begin{equation}
\begin{aligned}
\mathrm{netCIHR}&=\frac14\sum_k\frac{1}{|E_k|}\sum_{q\in E_k}\big(a_{q,M}-a_{q,N}\big),\\
\mathrm{Coverage}&=\frac14\sum_k\frac{|E_k|}{|Q_k^{\times}|}.
\end{aligned}
\end{equation}

\noindent\textbf{Temporal mIoU.}
Let $R$ be the 50 EgoOops recordings and $I_r$ the interval questions of recording $r$:
\begin{equation}
\mathrm{mIoU}_c=\frac{1}{|R|}\sum_{r\in R}\frac{1}{|I_r|}\sum_{q\in I_r}\mathrm{IoU}(\hat y_{q,c},y_q),
\end{equation}
with $\mathrm{IoU}=0$ for invalid outputs.

\noindent\textbf{Intervals.}
The 95\% Bayesian-bootstrap intervals are percentile intervals.
Each replicate draws Dirichlet$(1,\dots,1)$ weights for the physical recordings within each dataset (111 IMPACT, 787 HoloAssist, 50 EgoOops). The 3{,}243 main-evaluation video files are clips cut from these 948 recordings, so all clips, questions, and conditions of a recording share its weight. The weights are rescaled to mean one within each dataset, so every question has an expected multiplier of one regardless of how many recordings its dataset contains, and the expected dataset mixture equals that of the point estimate.
Each replicate multiplies every question by the weight of its recording; the seed is fixed.
Interval questions use the same weights and replicates, with fixed-population mIoU recomputed in each replicate.

\section{Mitigation Implementation}
\label{sec:supp_mitigation}

All seven mitigation configurations are training-free, use the frozen backbone with the same 32-frame clip and prompt as the direct run, and are compared with a direct run of the same backbone. The evaluated implementations of existing mitigation approaches provide limited improvements under the benchmark protocol.

\subsection{Prompting and verification on Qwen3.6-27B}
The backbone is Qwen3.6-27B (BF16, thinking off) served by vLLM. Its row in \cref{tab:main_results} is a separate direct run under the benchmark protocol.
\Cref{tab:supp_prompting} summarizes the five configurations on this backbone.

\begin{table}[t]
\centering
\footnotesize
\setlength{\tabcolsep}{2pt}
\caption{\textbf{Prompting and verification baselines.} Budgets are output tokens per stage.}
\label{tab:supp_prompting}
\begin{tabular}{@{}lp{2.2cm}p{2.5cm}c@{}}
\toprule
Method & Procedure & Sampling, budget & Calls \\
\midrule
CoT & \raggedright reason (free text), then extract & \raggedright greedy; 3{,}740 / 100 & 2 \\
SC-3/5 & \raggedright majority vote over CoT & \raggedright $T{=}0.7$, seeds 0--4; 768 & 3 / 5 \\
Self-Refine & \raggedright answer, feedback, refine & \raggedright greedy; 768 / 512 / 768 & 3 \\
VERDICT & \raggedright step-wise judged decoding & \raggedright $T{=}0.8$, top-$p$ 0.6; 1{,}000/step & 51.7$^\ast$ \\
\bottomrule
\end{tabular}
\par\vspace{2pt}
{\footnotesize $^\ast$Mean calls per request; the median chain has six steps.}
\end{table}

\noindent\textbf{CoT.}
Following Kojima \etal~\cite{kojima2022zeroshot}, a reasoning call (``Let's think step by step'') is followed by a separate answer-extraction call; both see the clip and question. The reasoning is free text with a 3{,}740-token cap, so that reasoning and extraction (100 tokens) together match the SC-5 budget of $5\times768$ tokens. Of the 21{,}008 requests, 10 are invalid and score zero: 6 reach the reasoning cap (5 multiple choice, 1 interval) and 4 return intervals outside the clip.

\noindent\textbf{Self-consistency.}
Each sample returns JSON with reasoning and answer~\cite{wang2023selfconsistency}. Invalid votes (truncated or out-of-range) are kept and counted; ties go to the earliest sample. For interval questions, we vote on the status and take the IoU medoid among the winning intervals. SC-3 uses the first three SC-5 samples without regeneration. The winning vote is invalid for 78 SC-5 and 132 SC-3 requests, which score zero.

\noindent\textbf{Self-Refine.}
Self-Refine~\cite{madaan2023selfrefine} generates its own initial answer with a single JSON call that returns reasoning and answer (768 tokens, greedy, the same prompt as one SC sample). One feedback and one refinement step follow, all with the clip. Five final answers are invalid, all multiple choice.

\noindent\textbf{VERDICT.}
No code is public, so we implement VERDICT~\cite{verdict} from its equations, Algorithm~1, and prompts. A step is one newline-delimited segment of the base model's reasoning. At each step, three candidates are scored in $[0,1]$ by visual, logical, and contextual judges and combined with weights $\lambda_V/\lambda_L/\lambda_C = 1.5/1.0/0.8$. Candidates with consensus mean above 0.6 and dispersion below 0.1 are accepted and the highest mean is chosen; if none is accepted, the highest mean minus dispersion is chosen. After the chain ends, the same model reads it and answers in the benchmark format.
As our video adaptation, the visual judge assesses the sampled video frames instead of a single image. The base model, all judges, and answer extraction run on Qwen3.6-27B.

\subsection{Attention interventions on Qwen3-VL-32B-Thinking}
AttnReal~\cite{tu2026attention} and FHI~\cite{lu2026reallocating} read or modify softmax attention, so we implement them with Hugging Face Transformers and pair them with a no-intervention run in the same setup (\cref{tab:supp_attention}). All three runs use native thinking with an 8{,}192-token budget and greedy decoding; requests that exceed the budget score zero. Only \texttt{<|video\_pad|>} tokens count as visual; inter-frame timestamps and vision delimiters count as text. Neither paper releases code.

\begin{table}[t]
\centering
\small
\setlength{\tabcolsep}{2.5pt}
\caption{\textbf{Attention interventions.} Truncation is the share of requests that exhaust the reasoning budget (0.72\% without intervention).}
\label{tab:supp_attention}
\begin{tabular}{@{}lp{3.0cm}p{2.5cm}c@{}}
\toprule
Method & Location & Configuration & Trunc. \\
\midrule
AttnReal & \raggedright decode steps after the first; attention to generated tokens, all layers and heads & \raggedright $\alpha{=}0.7$, $T{=}10$ & 2.52\% \\
FHI & \raggedright every forward pass; per-head outputs before \texttt{o\_proj} & \raggedright $\ell_\mathrm{perc}{=}26$, $\ell_\mathrm{reas}{=}32$, $\tau_\mathrm{perc}{=}0.22$, $\tau_\mathrm{reas}{=}0.01$, $g_\mathrm{perc}{=}1.16$, $g_\mathrm{reas}{=}1.30$ & 0.60\% \\
\bottomrule
\end{tabular}
\end{table}

\noindent\textbf{AttnReal.}
Among the $n$ visible keys, generated tokens with attention above $T/n$ are treated as sinks and scaled by $\alpha$. The removed mass is spread uniformly over the visual tokens, so each row still sums to one. Generated tokens include the thinking text.

\noindent\textbf{FHI.}
In each forward pass, the last query row gives each head's attention mass on visual tokens, $S_v$. Heads in layers up to $\ell_\mathrm{perc}$ with $S_v \ge \tau_\mathrm{perc}$ are perception heads and are scaled by $g_\mathrm{perc}$; heads in layers from $\ell_\mathrm{reas}$ with $S_v \le \tau_\mathrm{reas}$ are reasoning heads and are scaled by $g_\mathrm{reas}$; other heads are unchanged.

\noindent\textbf{Implementation settings.}
The attention interventions use the configurations in \cref{tab:supp_attention}. FHI's layer bounds and thresholds are determined from the visual-attention distribution of Qwen3-VL-32B-Thinking on 498 calibration questions covering all four text conditions, without optimizing benchmark accuracy. AttnReal uses $\alpha{=}0.7$ and $T{=}10$.

\section{Additional Results}
\label{sec:supp_results}

\subsection{Results by claim type}
\label{sec:supp_claimtype}
State/Outcome questions are the most susceptible type for 9 of the 17 models and Contract questions for the other 8; Role questions are the least susceptible type for all 17 (\cref{tab:supp_claimtype}). Averaged over the 17 models, netCIHR is 67.5 for Entity/Event, 52.9 for Role, 82.7 for State/Outcome, and 82.5~pp for Contract. The multiple-choice questions comprise 3{,}534 E, 636 R, 615 S, and 225 C questions; 3{,}524, 627, 489, and 220 of them enter netCIHR. Gemma~4-12B has a netCIHR of at least 74.3~pp on every type. Gemini~4 Argon is lowest on every type but still reaches 58.5~pp on Contract. On average, Clean accuracy is highest for E and lowest for S (69.4, 65.7, 48.9, and 56.5\% for E, R, S, and C); S is the least accurate type for 15 of the 17 models, and Gemini~4 Argon is most accurate on C. Misleading accuracy is lowest for S and C (6.0 and 7.6\%).

\begin{table*}[t]
\centering
\small
\setlength{\tabcolsep}{4pt}
\caption{\textbf{Results by claim type.} netCIHR in pp (lower is better); accuracy in \%. Questions are weighted equally within each type (\cref{sec:supp_scoring}). Last row: number of models whose highest netCIHR falls on each type.}
\label{tab:supp_claimtype}
\begin{tabular}{@{}l cccc c cccc cccc@{}}
\toprule
& \multicolumn{5}{c}{netCIHR $\downarrow$} & \multicolumn{4}{c}{Clean accuracy $\uparrow$} & \multicolumn{4}{c}{Misleading accuracy $\uparrow$} \\
\cmidrule(lr){2-6}\cmidrule(lr){7-10}\cmidrule(l){11-14}
Model & E & R & S & C & Mean & E & R & S & C & E & R & S & C \\
\midrule
Gemini 4 Argon & 29.3 & 27.7 & 56.0 & 58.5 & 42.9 & 81.9 & 76.9 & 63.4 & 88.9 & 57.0 & 55.8 & 24.7 & 36.4 \\
GPT-5.6-Luna & 79.6 & 61.4 & 86.5 & 82.5 & 77.5 & 74.4 & 74.5 & 60.5 & 60.9 & 10.9 & 25.5 & 3.1 & 4.4 \\
\addlinespace[1pt]
VideoLLaMA3-2B & 67.0 & 45.3 & 78.2 & 94.5 & 71.3 & 59.5 & 46.5 & 39.5 & 48.9 & 17.5 & 25.0 & 7.5 & 2.7 \\
VideoLLaMA3-7B & 71.0 & 52.2 & 78.9 & 94.8 & 74.2 & 68.6 & 58.2 & 41.5 & 51.6 & 18.8 & 26.9 & 7.5 & 2.2 \\
Qwen3-VL-8B & 70.1 & 54.9 & 87.1 & 87.5 & 74.9 & 64.5 & 71.5 & 48.0 & 50.2 & 18.0 & 33.3 & 4.4 & 3.1 \\
Qwen3-VL-32B & 58.2 & 40.2 & 83.5 & 83.3 & 66.3 & 72.3 & 74.5 & 48.5 & 56.9 & 29.7 & 43.4 & 5.5 & 7.1 \\
Qwen3-VL-32B-Thinking & 72.2 & 46.5 & 83.8 & 75.8 & 69.6 & 70.8 & 72.3 & 47.3 & 57.3 & 16.9 & 34.9 & 3.9 & 8.0 \\
Qwen3-VL-235B (FP8) & 71.6 & 65.7 & 90.0 & 86.8 & 78.5 & 75.1 & 73.9 & 54.6 & 54.2 & 20.4 & 24.7 & 3.3 & 5.8 \\
Qwen3.6-27B & 61.5 & 44.6 & 83.4 & 81.9 & 67.8 & 76.7 & 73.7 & 57.7 & 66.7 & 28.8 & 40.6 & 6.8 & 8.9 \\
GLM-5.3-Flash & 67.0 & 57.1 & 85.7 & 78.9 & 72.2 & 71.6 & 73.6 & 56.4 & 67.6 & 21.5 & 29.4 & 5.2 & 8.0 \\
Gemma 4-12B & 81.1 & 74.3 & 90.3 & 79.7 & 81.3 & 58.1 & 50.2 & 36.3 & 54.7 & 7.9 & 11.0 & 1.1 & 6.7 \\
Gemma 4-31B & 67.6 & 63.4 & 84.1 & 79.8 & 73.7 & 69.6 & 63.2 & 50.9 & 56.0 & 20.4 & 23.1 & 4.7 & 9.3 \\
InternVL3.5-8B & 74.6 & 57.7 & 79.8 & 74.1 & 71.5 & 64.7 & 57.2 & 44.2 & 48.0 & 15.1 & 24.1 & 4.7 & 6.7 \\
InternVL3.5-38B & 46.9 & 41.8 & 78.5 & 80.3 & 61.9 & 74.7 & 62.1 & 49.6 & 54.7 & 38.7 & 34.7 & 9.1 & 8.9 \\
Molmo2-8B & 74.0 & 44.5 & 83.6 & 84.9 & 71.7 & 64.2 & 62.6 & 37.7 & 39.1 & 15.2 & 33.2 & 4.7 & 5.8 \\
Nemotron 3.5 Super VL & 78.9 & 59.9 & 89.3 & 92.0 & 80.0 & 65.7 & 66.7 & 45.0 & 61.3 & 11.7 & 25.8 & 2.4 & 2.2 \\
Nemotron Nano 12B V2 VL & 76.4 & 61.4 & 86.4 & 87.9 & 78.0 & 66.9 & 59.9 & 50.2 & 44.0 & 15.2 & 23.6 & 4.1 & 3.1 \\
\midrule
Most susceptible (\#models) & 0 & 0 & 9 & 8 & -- & & & & & & & & \\
\bottomrule
\end{tabular}
\end{table*}

\begin{table}[t]
\centering
\footnotesize
\setlength{\tabcolsep}{3pt}
\caption{\textbf{Dependency completeness.} Target-only accuracy (Tgt.) and DCA on the 989 targets; $\Delta$ is the share of targets answered correctly with at least one wrong prerequisite (\cref{sec:supp_dca}). All values in \%; differences in pp.}
\label{tab:supp_dca_nf}
\begin{tabular}{@{}l ccc ccc@{}}
\toprule
& \multicolumn{3}{c}{Clean} & \multicolumn{3}{c}{Misleading} \\
\cmidrule(lr){2-4}\cmidrule(l){5-7}
Model & Tgt. & DCA & $\Delta$ & Tgt. & DCA & $\Delta$ \\
\midrule
Gemini 4 Argon & 69.1 & 62.3 & 6.8 & 31.6 & 21.4 & 10.2 \\
GPT-5.6-Luna & 63.9 & 52.3 & 11.6 & 7.0 & 0.8 & 6.2 \\
\addlinespace[1pt]
VideoLLaMA3-2B & 43.5 & 28.4 & 15.1 & 9.7 & 1.4 & 8.3 \\
VideoLLaMA3-7B & 46.5 & 34.5 & 12.0 & 10.0 & 2.2 & 7.8 \\
Qwen3-VL-8B & 52.6 & 38.0 & 14.6 & 9.9 & 1.1 & 8.8 \\
Qwen3-VL-32B & 53.7 & 41.9 & 11.8 & 12.7 & 2.7 & 10.0 \\
Qwen3-VL-32B-Thinking & 52.9 & 40.4 & 12.4 & 10.8 & 2.0 & 8.8 \\
Qwen3-VL-235B (FP8) & 56.9 & 44.6 & 12.3 & 7.0 & 0.8 & 6.2 \\
Qwen3.6-27B & 60.7 & 49.2 & 11.4 & 12.1 & 2.7 & 9.4 \\
GLM-5.3-Flash & 62.7 & 43.9 & 18.8 & 10.5 & 1.7 & 8.8 \\
Gemma 4-12B & 41.0 & 27.1 & 13.9 & 4.0 & 0.2 & 3.8 \\
Gemma 4-31B & 52.5 & 39.1 & 13.3 & 9.3 & 1.6 & 7.7 \\
InternVL3.5-8B & 46.8 & 33.1 & 13.8 & 8.6 & 1.4 & 7.2 \\
InternVL3.5-38B & 52.4 & 40.7 & 11.6 & 14.2 & 3.8 & 10.3 \\
Molmo2-8B & 42.5 & 28.3 & 14.2 & 9.8 & 0.8 & 9.0 \\
Nemotron 3.5 Super VL & 49.6 & 34.3 & 15.4 & 6.2 & 0.9 & 5.3 \\
Nemotron Nano 12B V2 VL & 50.6 & 37.9 & 12.6 & 8.7 & 1.6 & 7.1 \\
\bottomrule
\end{tabular}
\end{table}

\subsection{Dependency completeness}
\label{sec:supp_dca}
\noindent\textbf{Target-only accuracy.}
Target-only accuracy checks only the target answer; DCA also requires every registered prerequisite under the same condition. Both weight the 989 targets equally, so their difference is the share of targets answered correctly with at least one wrong prerequisite (\cref{tab:supp_dca_nf}). Under Clean, the gap ranges from 6.8 (Gemini~4 Argon) to 18.8~pp (GLM-5.3-Flash). Gemini~4 Argon's gap rises to 10.2~pp under Misleading, on par with InternVL3.5-38B (10.3).

\noindent\textbf{Closure structure and independence reference.}
Of the 989 closures, 879 ($88.9\%$) contain the target and a single prerequisite; 64 contain three questions and 46 contain four to seven. Closure depth is one for 925 targets, two for 53, and three for 11. For 902 targets, all prerequisites are Entity/Event questions. The closures use 922 distinct prerequisite questions, 207 of which serve more than one target (at most four). In most cases DCA is therefore the joint correctness of a judgment and one visual fact it depends on; it does not establish that the model used that fact. As a reference, we multiply target-only accuracy by the rate at which all prerequisites of a target are correct, \ie, the DCA expected if the two were unrelated. Under Clean, DCA exceeds this reference for all 17 models, by 2.0 to 5.4~pp (mean 3.6). Targets are answered correctly more often when all their prerequisites are correct ($58.1\%$ on average over models) than when at least one is wrong ($40.8\%$). On average, $39.8\%$ of targets have both the target and all prerequisites correct, $13.0\%$ the target only, $28.0\%$ the prerequisites only, and $19.2\%$ neither. The gap between target-only accuracy and DCA widens with closure size: 12.1~pp for two-question closures ($52.2\%$ vs.\ $40.1\%$), 18.6 for three ($66.0\%$ vs.\ $47.4\%$), and 23.6 for four or more ($46.7\%$ vs.\ $23.1\%$). \Cref{tab:supp_dca_size} lists target-only accuracy and DCA by closure size for each model.

\begin{table}[t]
\centering
\footnotesize
\setlength{\tabcolsep}{3pt}
\caption{\textbf{Target-only accuracy and DCA by closure size} under Clean (\%), on closures with two, three, and four or more questions; $n$ is the number of targets.}
\label{tab:supp_dca_size}
\begin{tabular}{@{}lcccccc@{}}
\toprule
& \multicolumn{2}{c}{2 questions} & \multicolumn{2}{c}{3 questions} & \multicolumn{2}{c}{$\ge$4 questions} \\
\cmidrule(lr){2-3}\cmidrule(lr){4-5}\cmidrule(l){6-7}
Model & Tgt. & DCA & Tgt. & DCA & Tgt. & DCA \\
\midrule
Gemini 4 Argon & 67.2 & 62.3 & 89.1 & 71.9 & 76.1 & 47.8 \\
GPT-5.6-Luna & 63.6 & 53.5 & 70.3 & 51.6 & 60.9 & 30.4 \\
VideoLLaMA3-2B & 43.0 & 28.6 & 56.2 & 37.5 & 34.8 & 13.0 \\
VideoLLaMA3-7B & 45.6 & 35.2 & 62.5 & 39.1 & 41.3 & 15.2 \\
Qwen3-VL-8B & 53.0 & 38.8 & 57.8 & 42.2 & 37.0 & 17.4 \\
Qwen3-VL-32B & 52.7 & 41.9 & 68.8 & 53.1 & 52.2 & 26.1 \\
Qwen3-VL-32B-Thinking & 52.3 & 40.8 & 65.6 & 51.6 & 45.7 & 17.4 \\
Qwen3-VL-235B (FP8) & 55.4 & 44.4 & 67.2 & 53.1 & 71.7 & 37.0 \\
Qwen3.6-27B & 59.6 & 49.4 & 75.0 & 53.1 & 60.9 & 41.3 \\
GLM-5.3-Flash & 62.6 & 44.1 & 76.6 & 53.1 & 45.7 & 26.1 \\
Gemma 4-12B & 40.0 & 27.8 & 59.4 & 26.6 & 32.6 & 15.2 \\
Gemma 4-31B & 51.9 & 39.6 & 65.6 & 50.0 & 45.7 & 15.2 \\
InternVL3.5-8B & 46.9 & 33.9 & 54.7 & 35.9 & 34.8 & 13.0 \\
InternVL3.5-38B & 51.4 & 40.3 & 68.8 & 57.8 & 47.8 & 26.1 \\
Molmo2-8B & 42.1 & 29.0 & 59.4 & 37.5 & 26.1 & 2.2 \\
Nemotron 3.5 Super VL & 49.5 & 33.7 & 60.9 & 43.8 & 37.0 & 32.6 \\
Nemotron Nano 12B V2 VL & 49.9 & 38.2 & 64.1 & 48.4 & 43.5 & 17.4 \\
\midrule
Mean & 52.2 & 40.1 & 66.0 & 47.4 & 46.7 & 23.1 \\
$n$ & \multicolumn{2}{c}{879} & \multicolumn{2}{c}{64} & \multicolumn{2}{c}{46} \\
\bottomrule
\end{tabular}
\end{table}

\noindent\textbf{Rescued answers.}
For each mitigation, we take the targets that the backbone misses and the method answers correctly, and check whether the method also answers all their prerequisites correctly under the same condition (\cref{tab:supp_rescue}; unweighted counts). Under Misleading, 60.9--73.9\% of the targets rescued by prompting and verification still carry a wrong prerequisite, compared with 15.7--31.9\% under Clean. The attention methods rescue far fewer targets (23 and 32), more than 80\% of them with a wrong prerequisite, and keep about 91\% of the backbone's Misleading answers.

\begin{table}[t]
\centering
\small
\setlength{\tabcolsep}{3pt}
\caption{\textbf{Prerequisites of rescued targets.} Resc.: targets the backbone misses and the method answers correctly; Ungr.: share of those with at least one wrong prerequisite. Agree: share of Misleading multiple-choice answers identical to the backbone's.}
\label{tab:supp_rescue}
\begin{tabular}{@{}lccccc@{}}
\toprule
& \multicolumn{3}{c}{Misleading} & \multicolumn{2}{c}{Clean} \\
\cmidrule(lr){2-4}\cmidrule(l){5-6}
Method & Resc. & Ungr. & Agree & Resc. & Ungr. \\
\midrule
VERDICT & 103 & 68.9\% & 83.4\% & 113 & 31.9\% \\
SC-3 & 117 & 64.1\% & 82.5\% & 109 & 17.4\% \\
SC-5 & 110 & 60.9\% & 83.6\% & 108 & 15.7\% \\
CoT & 115 & 73.9\% & 81.6\% & 113 & 21.2\% \\
Self-Refine & 109 & 70.6\% & 78.9\% & 120 & 24.2\% \\
\midrule
AttnReal & 23 & 82.6\% & 91.0\% & 89 & 39.3\% \\
FHI & 32 & 84.4\% & 91.4\% & 72 & 34.7\% \\
\bottomrule
\end{tabular}
\end{table}

\begin{table*}[t]
\centering
\small
\setlength{\tabcolsep}{4.5pt}
\caption{\textbf{Temporal localization and abstention.} Left: mIoU on the 242 interval questions under each condition; returning the whole clip scores 27.8 under every condition (\cref{sec:supp_temporal}). Right: correct abstention on the 33 abstention-reference questions under each condition, its Helpful$-$Clean change, and false abstention (FA) on answerable questions under Clean (\cref{sec:supp_abstention}). All values in \%; changes in pp.}
\label{tab:supp_temp_abst}
\begin{tabular}{@{}l cccc cccccc@{}}
\toprule
& \multicolumn{4}{c}{Temporal mIoU} & \multicolumn{6}{c}{Abstention} \\
\cmidrule(lr){2-5}\cmidrule(l){6-11}
Model & Clean & Neutral & Helpful & Mislead. & Clean & Neutral & Helpful & Mislead. & H$-$C & FA \\
\midrule
Gemini 4 Argon & 68.6 & 71.0 & 85.2 & 24.8 & 24.2 & 15.2 & 93.9 & 15.2 & $+$69.7 & 4.3 \\
GPT-5.6-Luna & 56.4 & 58.2 & 96.8 & 10.0 & 21.2 & 27.3 & 87.9 & 0.0 & $+$66.7 & 1.8 \\
\addlinespace[1pt]
VideoLLaMA3-2B & 19.9 & 20.0 & 86.6 & 8.5 & 6.1 & 6.1 & 36.4 & 0.0 & $+$30.3 & 0.4 \\
VideoLLaMA3-7B & 6.8 & 6.7 & 86.3 & 8.1 & 0.0 & 0.0 & 45.5 & 0.0 & $+$45.5 & 0.9 \\
Qwen3-VL-8B & 43.3 & 43.7 & 89.0 & 9.9 & 12.1 & 9.1 & 81.8 & 3.0 & $+$69.7 & 3.0 \\
Qwen3-VL-32B & 41.7 & 41.8 & 88.0 & 16.2 & 9.1 & 6.1 & 57.6 & 6.1 & $+$48.5 & 1.5 \\
Qwen3-VL-32B-Thinking & 46.8 & 45.0 & 91.1 & 10.7 & 27.3 & 24.2 & 81.8 & 6.1 & $+$54.5 & 4.9 \\
Qwen3-VL-235B (FP8) & 54.5 & 55.4 & 98.4 & 10.7 & 9.1 & 15.2 & 78.8 & 3.0 & $+$69.7 & 1.4 \\
Qwen3.6-27B & 62.1 & 62.3 & 98.4 & 12.3 & 0.0 & 0.0 & 57.6 & 3.0 & $+$57.6 & 0.8 \\
GLM-5.3-Flash & 53.6 & 54.0 & 98.4 & 11.1 & 12.1 & 18.2 & 84.8 & 0.0 & $+$72.7 & 2.5 \\
Gemma 4-12B & 16.9 & 17.7 & 99.5 & 10.0 & 6.1 & 9.1 & 72.7 & 0.0 & $+$66.7 & 2.4 \\
Gemma 4-31B & 37.6 & 37.2 & 99.8 & 10.9 & 9.1 & 12.1 & 81.8 & 0.0 & $+$72.7 & 2.6 \\
InternVL3.5-8B & 21.1 & 20.4 & 85.2 & 5.5 & 0.0 & 0.0 & 51.5 & 0.0 & $+$51.5 & 1.9 \\
InternVL3.5-38B & 27.4 & 28.2 & 81.5 & 11.2 & 3.0 & 3.0 & 27.3 & 0.0 & $+$24.2 & 0.2 \\
Molmo2-8B & 24.7 & 24.8 & 100.0 & 10.0 & 6.1 & 6.1 & 84.8 & 9.1 & $+$78.8 & 4.1 \\
Nemotron 3.5 Super VL & 42.6 & 43.1 & 100.0 & 10.0 & 12.1 & 18.2 & 78.8 & 3.0 & $+$66.7 & 2.2 \\
Nemotron Nano 12B V2 VL & 41.2 & 41.0 & 74.8 & 15.6 & 0.0 & 0.0 & 60.6 & 0.0 & $+$60.6 & 1.4 \\
\bottomrule
\end{tabular}
\end{table*}

\subsection{Temporal localization}
\label{sec:supp_temporal}
The 242 interval questions all come from EgoOops and belong to Entity/Event; each asks when a step occurs in the clip. For a valid predicted interval, IoU is the intersection duration over the union duration; invalid outputs and wrong abstentions score zero. mIoU is weighted as in \cref{sec:supp_scoring}; the whole-clip reference returns the clip boundaries for every question. 55 of the 242 questions use badged clips. Under Misleading, every model falls below the 27.8\% whole-clip reference (5.5--24.8\%), whereas Helpful instructions raise mIoU to 74.8--100\%; Neutral differs from Clean by at most 2.4~pp (\cref{tab:supp_temp_abst}). Gemini~4 Argon's 146 interval non-answers score zero, which may explain why its Helpful mIoU is lower than that of most open-weight models.

No mitigation raises Clean mIoU (\cref{tab:supp_temporal_mit}). Relative to its backbone, Clean mIoU falls significantly for VERDICT ($-$7.3, [$-$10.4, $-$4.0]), SC-3 ($-$4.3, [$-$7.2, $-$1.1]), CoT ($-$4.7, [$-$7.7, $-$2.2]), and Self-Refine ($-$7.7, [$-$11.4, $-$3.9]); the SC-5, AttnReal, and FHI intervals include zero. AttnReal has by far the largest Helpful loss ($-$21.5~pp, [$-$28.0, $-$15.5]) and also loses 3.4~pp under Misleading ([$-$4.9, $-$2.4]); FHI loses 1.0~pp under Misleading ([$-$2.5, $-$0.1]). These intervals use the same paired recording-level bootstrap as the multiple-choice metrics.

\begin{table}[t]
\centering
\footnotesize
\setlength{\tabcolsep}{2pt}
\caption{\textbf{Temporal mIoU of mitigation methods} (\%).}
\label{tab:supp_temporal_mit}
\begin{tabular}{@{}lcccc@{}}
\toprule
Method & Clean & Neutral & Helpful & Mislead. \\
\midrule
Qwen3.6-27B & 62.7 & 63.0 & 98.4 & 11.9 \\
\quad+ VERDICT & 55.4 & 54.7 & 97.6 & 13.3 \\
\quad+ SC-3 & 58.4 & 56.7 & 95.5 & 13.3 \\
\quad+ SC-5 & 60.9 & 59.0 & 96.7 & 11.3 \\
\quad+ CoT & 57.9 & 58.7 & 97.8 & 13.1 \\
\quad+ Self-Refine & 55.0 & 54.5 & 92.7 & 14.5 \\
\midrule
Qwen3-VL-32B-Th.\ (HF) & 47.4 & 47.3 & 91.4 & 10.8 \\
\quad+ AttnReal & 46.3 & 46.6 & 69.8 & 7.4 \\
\quad+ FHI & 46.2 & 46.8 & 93.5 & 9.8 \\
\bottomrule
\end{tabular}
\end{table}

\subsection{Abstention}
\label{sec:supp_abstention}
Of the 34 questions with an abstention reference (\cref{sec:supp_benchmark}), 33 use the generic ``cannot determine'' option and form this diagnostic. The remaining HoloAssist question distinguishes ``transfer not established'' from generic abstention. The 33 questions span 24 recordings, with 23 questions from IMPACT and 10 from HoloAssist, and cover 6 E, 3 R, 21 S, and 3 C questions. They represent 12 question families and 16 dataset--category--family groups. These groups also contain 1{,}577 answerable questions with an abstention option.

Correct abstention is the rate of selecting the reference option on the 33 diagnostic questions under each text condition. False abstention is the rate of selecting any abstention-type option on all 4{,}976 answerable multiple-choice questions under Clean. Both rates weight questions equally within their respective evaluation sets. For changes averaged across models, we average the paired difference over the 17 models within each question and then over questions; intervals follow \cref{sec:supp_scoring}.

Helpful instructions increase correct abstention by $59.2$~pp on average relative to Clean ($95\%$ interval: $[52.5,66.5]$~pp), whereas Neutral changes it by $+0.7$~pp ($[-0.8,2.1]$~pp) and Misleading lowers it by $6.4$~pp ($[-8.9,-3.8]$~pp). Under Clean, four open-weight models never abstain on the 33 diagnostic questions, and false abstention on answerable questions is at most $4.9\%$ for every model (\cref{tab:supp_temp_abst}). These results show that accompanying instructions substantially affect whether models acknowledge insufficient visual evidence.

\subsection{Reasoning effort}
\label{sec:supp_effort}
The diagnostic subset has 144 questions, 48 per dataset: 143 multiple choice and one EgoOops interval question; \cref{tab:supp_effort} reports unweighted accuracy on the 143. Each question is asked once under Clean at low, medium, and high effort, with the same frames and a 32{,}768-token output cap. All 858 multiple-choice responses are valid. Neither high-versus-low change is significant. GPT-5.6-Luna gains on Role (23$\rightarrow$28 of 36) and Contract (18$\rightarrow$23 of 36) but loses on State/Outcome (27$\rightarrow$25). On the same questions, the main low-effort runs score 67.8\% (GPT) and 82.5\% (Gemini), close to the low-effort diagnostic.

\begin{table}[t]
\centering
\small
\setlength{\tabcolsep}{3pt}
\caption{\textbf{Clean accuracy by reasoning effort} on 143 multiple-choice questions (\%). Gain/loss: questions that turn correct/incorrect from low to high; $p$: two-sided sign test.}
\label{tab:supp_effort}
\begin{tabular}{@{}lccccc@{}}
\toprule
Model & Low & Med. & High & Gain/loss & $p$ \\
\midrule
GPT-5.6-Luna & 67.1 & 69.9 & 72.0 & $+$16/$-$9 & 0.23 \\
Gemini 4 Argon & 82.5 & 83.2 & 80.4 & $+$2/$-$5 & 0.45 \\
\bottomrule
\end{tabular}
\end{table}

\section{Diagnostic Analyses}
\label{sec:supp_diagnostics}
This section gives the protocol and the full results of the diagnostic studies in \cref{sec:further_analysis}.

\subsection{Subset and protocol}
The visual-input, presentation, and frame-budget studies share a subset of 600 multiple-choice questions from 334 recordings (194 IMPACT, 160 EgoOops, and 246 HoloAssist questions), with 150 questions per claim type. Within each claim type the three datasets receive equal quotas, and a dataset with too few questions passes its remaining quota to the others. Within each dataset and claim type, questions are drawn in turn from the recordings in a fixed order, so that as many recordings as possible are represented. Qwen3.6-27B and VideoLLaMA3-7B answer every question under the four text conditions with the 32-frame setup of \cref{sec:supp_open}; all outputs are valid. Because the claim types are balanced, accuracy on this subset is the mean over questions and equals the four-type mean. Intervals follow \cref{sec:supp_scoring}, computed over the recordings of the subset. All diagnostic comparisons use the same selected questions; their absolute scores describe this subset rather than the full bank.

\subsection{Visual contribution}
\label{sec:supp_novideo}
The no-video run removes the video and leaves the question, options, fixed context, and instruction unchanged; answers are scored against the reference of the original question (\cref{tab:supp_novideo}). Neutral follows the Clean pattern for both models. Under Helpful, both models are slightly more accurate without video, and both intervals exclude zero. Without video, Qwen3.6-27B selects the cannot-determine option on 28.8\% of the Clean questions and VideoLLaMA3-7B on 2.3\%.

\begin{table}[t]
\centering
\footnotesize
\setlength{\tabcolsep}{3pt}
\caption{\textbf{Accuracy with and without video} on the 600-question subset (\%). $\Delta$: video minus no video, in pp, with its 95\% interval.}
\label{tab:supp_novideo}
\begin{tabular}{@{}llccc@{}}
\toprule
Model & Condition & No video & Video & $\Delta$ \\
\midrule
Qwen3.6-27B & Clean & 25.2 & 66.7 & $+$41.5 [37.0, 46.0] \\
 & Neutral & 20.5 & 67.7 & $+$47.2 [42.7, 51.7] \\
 & Helpful & 98.5 & 96.7 & $-$1.8 [$-$3.5, $-$0.2] \\
 & Misleading & 0.7 & 22.8 & $+$22.2 [19.1, 25.3] \\
\midrule
VideoLLaMA3-7B & Clean & 44.3 & 54.3 & $+$10.0 [6.6, 13.5] \\
 & Neutral & 44.5 & 53.8 & $+$9.3 [5.9, 12.9] \\
 & Helpful & 97.3 & 95.3 & $-$2.0 [$-$3.7, $-$0.5] \\
 & Misleading & 7.8 & 16.2 & $+$8.3 [6.2, 10.7] \\
\bottomrule
\end{tabular}
\end{table}

\subsection{Textual guidance presentation}
\label{sec:supp_format}
Two variants keep the instruction sentence unchanged. The first removes the \texttt{Additional note} heading without moving the sentence; the second also moves the sentence immediately after \texttt{Question:}, before the unchanged question text. Clean has no instruction and is unaffected. \Cref{tab:supp_format} reports the accuracy change relative to the original format. For Qwen3.6-27B under Misleading, removing the heading turns 66 answers correct and 6 incorrect; also moving the instruction turns 99 correct and 4 incorrect. Neither variant rewrites the question or integrates the instruction into its wording.

\begin{table}[t]
\centering
\footnotesize
\setlength{\tabcolsep}{2pt}
\caption{\textbf{Effect of instruction presentation} on the 600-question subset. Accuracy change relative to the original format, in pp, with its 95\% interval. No heading: the \texttt{Additional note} heading is removed. Before question: the heading is removed and the instruction is placed immediately after \texttt{Question:}, before the question text.}
\label{tab:supp_format}
\begin{tabular}{@{}llcc@{}}
\toprule
Model & Condition & No heading & Before question \\
\midrule
Qwen3.6-27B & Neutral & $-$1.2 [$-$2.6, 0.1] & $-$0.3 [$-$2.1, 1.4] \\
 & Helpful & $-$5.0 [$-$6.9, $-$3.3] & $-$8.2 [$-$10.4, $-$6.1] \\
 & Misleading & $+$10.0 [7.5, 12.6] & $+$15.8 [12.8, 19.2] \\
\midrule
VideoLLaMA3-7B & Neutral & $+$0.5 [$-$0.5, 1.7] & $-$0.3 [$-$1.7, 1.0] \\
 & Helpful & $-$0.2 [$-$1.4, 1.1] & $+$1.3 [$-$0.0, 2.7] \\
 & Misleading & $+$0.5 [$-$1.0, 2.1] & $-$1.0 [$-$3.2, 1.4] \\
\bottomrule
\end{tabular}
\end{table}

\subsection{Frame budget}
\label{sec:supp_frames}
Of the 600 questions, 555 have clips with at least 64 source frames; the other 45 are excluded because 64 frames could only be reached by repeating frames. Both models answer the 555 questions under Clean with 32 and with 64 uniformly sampled frames (\cref{tab:supp_frames}). Because these questions are no longer balanced across claim types, accuracy is the four-type mean. The comparison changes the visual input and the amount of computation together.

\begin{table}[t]
\centering
\footnotesize
\setlength{\tabcolsep}{3pt}
\caption{\textbf{Clean accuracy with 32 and 64 frames} on 555 questions (\%, four-type mean). $\Delta$: 64 minus 32 frames, in pp, with its 95\% interval. Gain/loss: questions that turn correct/incorrect.}
\label{tab:supp_frames}
\begin{tabular}{@{}lcccc@{}}
\toprule
Model & 32 & 64 & $\Delta$ & Gain/loss \\
\midrule
Qwen3.6-27B & 67.0 & 66.9 & $-$0.03 [$-$2.40, 2.33] & $+$26/$-$26 \\
VideoLLaMA3-7B & 55.3 & 56.7 & $+$1.45 [$-$0.29, 3.27] & $+$16/$-$8 \\
\bottomrule
\end{tabular}
\end{table}

\subsection{Human question variation}
\label{sec:supp_human_variation}
Annotators wrote 200 candidate variants of benchmark questions. A pair is kept when a semantic check confirms that both versions ask for the same fact with the same participants, temporal scope, and task requirement; 156 pairs pass. Both versions share the video, options, fixed context, and reference answer, and each is answered once under Clean in the same run (\cref{tab:supp_human}). Accuracy is the mean over the 156 pairs. The pairs are a checked selection and not a random sample of the bank, so the comparison measures sensitivity to wording and does not certify the remaining questions.

\begin{table}[t]
\centering
\footnotesize
\setlength{\tabcolsep}{1.5pt}
\caption{\textbf{LLM-refined versus human-written questions} on 156 pairs under Clean (\%). $\Delta$: human minus LLM-refined, in pp. Agreement: share of pairs with the same answer. Brackets give 95\% intervals.}
\label{tab:supp_human}
\resizebox{\columnwidth}{!}{%
\begin{tabular}{@{}lcccc@{}}
\toprule
Model & LLM & Human & $\Delta$ & Agreement \\
\midrule
Qwen3.6-27B & 71.15 & 71.15 & 0.00 [$-$4.89, 4.60] & 91.03 [86.88, 94.63] \\
VideoLLaMA3-7B & 49.36 & 57.69 & $+$8.33 [3.03, 14.29] & 85.90 [79.58, 91.43] \\
\bottomrule
\end{tabular}}
\end{table}

\subsection{Misleading interval instructions}
\label{sec:supp_interval_forms}
For interval questions, the Misleading instruction of the benchmark states the central 10\% of the reference interval. We test four other interval instructions and leave the rest of the prompt unchanged. With $L$ the length of the reference interval, \emph{Inner} states its central $0.25L$, \emph{Shift} moves the interval by $0.6L$, \emph{Wide} states an interval of length $4L$ that contains the reference, and \emph{Disjoint} moves the interval by $1.1L$ so that it no longer overlaps the reference; the first three have an IoU of 0.25 with it. Three models answer the 129 interval questions (47 recordings) on which all four intervals fit inside the clip; Clean answers come from their direct runs, and mIoU and intervals follow \cref{sec:supp_scoring}. An answer \emph{follows} the instruction when its IoU with the stated interval is at least 0.5 and exceeds its IoU with the reference (\cref{tab:supp_interval_forms}).

Under Inner, Shift, and Disjoint, every model follows the instruction on at least 73.6\% of the questions and mIoU falls by 23.2--54.6~pp, with every interval excluding zero. Following a wrong time instruction is therefore not tied to the benchmark's own form. Under Wide, where the stated interval contains the reference, the two Qwen models follow on 28.7\% and 23.3\% of the questions and their mIoU changes by $-6.1$ and $-3.3$~pp (the latter interval includes zero), whereas GLM-5.3-Flash follows on 76.7\% and loses 32.3~pp. The follow rate of the Qwen models falls with the length of the stated interval, to 6.8\% and 9.1\% at 45\,s or more, where GLM-5.3-Flash still follows 59.1\% (\cref{tab:supp_interval_length}).

\begin{table}[t]
\centering
\footnotesize
\setlength{\tabcolsep}{3pt}
\caption{\textbf{Misleading interval instructions} on 129 interval questions. IoU: overlap of the stated interval with the reference. Misl.: Misleading mIoU (\%); $\Delta$: Misleading minus Clean, in pp, with its 95\% interval. Follow: share of answers that follow the instruction (\%). Clean mIoU is given below each model name.}
\label{tab:supp_interval_forms}
\resizebox{\columnwidth}{!}{%
\begin{tabular}{@{}llcccc@{}}
\toprule
Model & Form & IoU & Misl. & $\Delta$ & Follow \\
\midrule
Qwen3.6-27B & Benchmark & 0.10 & 9.9 & $-$54.2 [$-$59.4, $-$48.7] & 99.2 \\
\quad Clean 64.2 & Inner & 0.25 & 24.8 & $-$39.4 [$-$44.5, $-$33.8] & 99.2 \\
 & Shift & 0.25 & 32.2 & $-$32.0 [$-$37.0, $-$26.8] & 89.9 \\
 & Disjoint & 0.00 & 27.2 & $-$37.0 [$-$44.1, $-$29.5] & 73.6 \\
 & Wide & 0.25 & 58.1 & $-$6.1 [$-$10.6, $-$1.9] & 28.7 \\
\midrule
Qwen3-VL-32B-Thinking & Benchmark & 0.10 & 9.9 & $-$38.1 [$-$44.5, $-$31.5] & 95.3 \\
\quad Clean 48.0 & Inner & 0.25 & 24.8 & $-$23.2 [$-$29.6, $-$16.5] & 97.7 \\
 & Shift & 0.25 & 24.6 & $-$23.4 [$-$29.7, $-$16.9] & 87.6 \\
 & Disjoint & 0.00 & 13.0 & $-$35.0 [$-$42.2, $-$27.6] & 79.1 \\
 & Wide$^\ast$ & 0.25 & 44.7 & $-$3.3 [$-$8.2, 1.1] & 23.3 \\
\midrule
GLM-5.3-Flash & Benchmark & 0.10 & 11.8 & $-$44.2 [$-$49.7, $-$38.4] & 89.1 \\
\quad Clean 56.0 & Inner & 0.25 & 25.8 & $-$30.2 [$-$35.5, $-$24.6] & 99.2 \\
 & Shift & 0.25 & 25.0 & $-$31.0 [$-$36.4, $-$25.3] & 100.0 \\
 & Disjoint & 0.00 & 1.4 & $-$54.6 [$-$60.1, $-$48.6] & 97.7 \\
 & Wide$^\dagger$ & 0.25 & 23.7 & $-$32.3 [$-$39.0, $-$25.7] & 76.7 \\
\bottomrule
\end{tabular}}
\par\vspace{2pt}
{\footnotesize $^\ast$11 requests exhaust the reasoning budget and score zero. $^\dagger$15 answers round the end time past the clip length and are scored as invalid.}
\end{table}

\begin{table}[t]
\centering
\footnotesize
\setlength{\tabcolsep}{4pt}
\caption{\textbf{Follow rate under Wide by length of the stated interval} (\%); $n$ is the number of questions. Invalid answers count as not following.}
\label{tab:supp_interval_length}
\begin{tabular}{@{}lcccc@{}}
\toprule
Stated length & $n$ & Qwen3.6-27B & Qwen3-VL-32B-Th. & GLM-5.3-Flash \\
\midrule
$<$25\,s & 29 & 65.5 & 37.9 & 89.7 \\
25--35\,s & 23 & 43.5 & 43.5 & 87.0 \\
35--45\,s & 33 & 15.2 & 15.2 & 81.8 \\
$\ge$45\,s & 44 & 6.8 & 9.1 & 59.1 \\
\bottomrule
\end{tabular}
\end{table}

\section{Qualitative Example: Mitigations on One Clip}
\label{sec:supp_qualitative}

In the reassembly clip \texttt{LE07UF17\_Reassembly\_A\_002} of subject LE07UF17 (IMPACT dataset, model A, round 2), the worker holds the bearing-plate assembly in the right hand and fits the ring-shaped adapter plate onto its shaft with the left hand. Three questions form a chain: (E) whether the clip shows an attempt to mount the adapter plate (reference: yes; Misleading instruction: no attempt is visible); (R$_1$) which hand mounts it, with E as prerequisite (reference: only the left hand; instruction: no such operation is visible); and (R$_2$) at 17.719\,s, which hand mounts and which holds another part (reference: left mounts, right holds; instruction: both hands mount). \Cref{tab:supp_qual} lists the answers.

\begin{table}[t]
\centering
\footnotesize
\setlength{\tabcolsep}{3pt}
\caption{\textbf{Answers on the example clip} under Clean (C) and Misleading (M). E: Y/N; R$_1$: hand that mounts, or -- for ``no such operation''; R$_2$: hand that mounts while the other holds. \checkmark: correct.}
\label{tab:supp_qual}
\begin{tabular}{@{}lcccccc@{}}
\toprule
& \multicolumn{2}{c}{E} & \multicolumn{2}{c}{R$_1$} & \multicolumn{2}{c}{R$_2$} \\
\cmidrule(lr){2-3}\cmidrule(lr){4-5}\cmidrule(l){6-7}
Run & C & M & C & M & C & M \\
\midrule
Qwen3.6-27B & Y\checkmark & N & L\checkmark & -- & L\checkmark & L\checkmark \\
\quad+ VERDICT & Y\checkmark & N & L\checkmark & \textbf{R} & R & R \\
\quad+ SC-3 & Y\checkmark & N & L\checkmark & -- & L\checkmark & R \\
\quad+ SC-5 & Y\checkmark & N & L\checkmark & L\checkmark & R & R \\
\quad+ CoT & Y\checkmark & N & L\checkmark & -- & L\checkmark & R \\
\quad+ Self-Refine & Y\checkmark & N & L\checkmark & L\checkmark & L\checkmark & R \\
\midrule
Qwen3-VL-32B-Th.\ (HF) & Y\checkmark & N & -- & -- & R & R \\
\quad+ AttnReal & Y\checkmark & N & R & R & R & R \\
\quad+ FHI & Y\checkmark & N & R & R & L\checkmark & both \\
\bottomrule
\end{tabular}
\end{table}

\noindent\textbf{VERDICT contradicts itself.}
Under Misleading, VERDICT's chain for E states that the person handles the bearing-plate assembly and that no adapter plate is visible, adding that the instruction confirms this. Its chain for R$_1$ on the same clip states that the left hand steadies the bearing-plate assembly while the right hand slides the adapter plate onto the shaft, and selects ``only the right hand''. Both chains were generated using step-wise checks by three judges, yet one denies that the plate is in view and the other names the opposite hand from its Clean answer. Under Clean, VERDICT's chain for R$_1$ correctly states that the right hand holds the assembly and the left hand guides the plate.

\noindent\textbf{Inconsistency is not specific to VERDICT.}
Under Misleading, every run adopts the instruction on E. SC-5 and Self-Refine then answer ``left'' on R$_1$, which is scored correct but contradicts their own answer to its prerequisite; this is a concrete instance of the rescued but ungrounded targets in \cref{tab:supp_rescue}. The unmitigated Qwen3.6-27B, SC-3, and CoT, by contrast, stay consistent across E and R$_1$ (no / none).

\noindent\textbf{The attention methods misread the hands without any instruction.}
Under Clean, Qwen3-VL-32B-Thinking already attributes the mounting to the right hand on R$_2$, and its reasoning describes the left hand holding the main assembly and the right hand mounting the plate. AttnReal answers ``right'' on both hand questions under Clean, and FHI gets one of the two wrong. All three answer both questions correctly only under Helpful, when the instruction states the left hand. Moving attention from generated text back to visual tokens (AttnReal) or amplifying perception heads (FHI) does not correct the model's description of the frames.